\documentclass[journal]{IEEEtran}

\usepackage{graphicx}
\usepackage{tabularx}
\usepackage{booktabs}
\usepackage{amsmath,amssymb}
\usepackage{multirow}
\usepackage[numbers,sort&compress]{natbib}

\usepackage{amsmath,amsfonts}
\usepackage{algorithmic}
\usepackage{array}
\usepackage[caption=false,font=normalsize,labelfont=sf,textfont=sf]{subfig}
\usepackage{textcomp}
\usepackage{stfloats}
\usepackage{url}
\usepackage{verbatim}
\usepackage{graphicx}
\def\BibTeX{{\rm B\kern-.05em{\sc i\kern-.025em b}\kern-.08em T\kern-.1667em\lower.7ex\hbox{E}\kern-.125emX}}
\usepackage{balance}

\usepackage[colorlinks=true,linkcolor=blue,citecolor=blue,urlcolor=blue]{hyperref}
\usepackage{cleveref}

 \usepackage{microtype}

 \renewcommand{\paragraph}[1]{\vspace{.5em}\noindent\textbf{#1.}}

\crefname{figure}{Fig.}{Figs.}
\Crefname{figure}{Fig.}{Figs.}
\crefname{table}{Table}{Tables}
\Crefname{table}{Table}{Tables}
\crefname{section}{Section}{Sections}
\Crefname{section}{Section}{Sections}
\crefname{subsection}{Section}{Sections}
\Crefname{subsection}{Section}{Sections}
\crefname{appendix}{Appendix}{Appendices}
\Crefname{appendix}{Appendix}{Appendices}
\crefformat{equation}{(#2#1#3)}

\newcommand{\eg}{\textit{e}.\textit{g}.}

\begin{document}
\title{A Benchmark and Physics-Aware Framework for Joint UAV Low-Light Enhancement and Deblurring with Flight-State Priors}
\author{\textit{Ronghua~Xu\textsuperscript{1}, Jin~Xie\textsuperscript{1},
    Jing~Nie\textsuperscript{1}, Jiale~Cao\textsuperscript{2}, Yanwei~Pang\textsuperscript{2}}%
    \thanks{\textsuperscript{1}Chongqing University, Chongqing 400044, China. Ronghua Xu and Jin Xie are with the School of Big Data and Software Engineering. Jing Nie is with the School of Microelectronics and Communication Engineering.}%
    \thanks{\textsuperscript{2}School of Electrical and Information Engineering, Tianjin University, Tianjin 300072, China.}%
}
\markboth{UAV-DarkBlur}{Xu \MakeLowercase{\textit{et al.}}: UAV-DarkBlur}
\maketitle

\begin{abstract}
    
    Low-light UAV imaging couples insufficient illumination with motion blur, as longer exposures amplify motion blur and produce spatially varying blur governed by viewing geometry and flight states. Despite advances in joint low-light enhancement and deblurring, UAV-specific benchmarks remain scarce, and existing restoration methods largely overlook readily available flight states. We introduce UAV-DarkBlur, the first benchmark for joint low-light enhancement and deblurring of UAV images with frame-aligned flight logs. It comprises 20,901 synthetic image pairs and 1,048 real images covering diverse scenes and flight conditions. Building on this benchmark, we propose UAV-DBIR, a lightweight physics-aware network combining frequency-aware enhancement with flight-state-guided deblurring. Its Dual-Band Amplitude Modulator (DBAM) independently adjusts global luminance and local contrast, followed by low-rank denoising to suppress amplified noise. For deblurring, flight-state parameters inform a directional blur kernel set and image-specific geometry maps encoding depth-dependent translational and position-dependent rotational image motion. These complementary priors guide spatially adaptive inverse filtering through a Geometry Kernel Modulator (GKM). Experiments demonstrate superior restoration on the synthetic subset with the fewest parameters among the compared state-of-the-art methods, alongside competitive restoration on real captures. Improved downstream vehicle detection further supports flight-state-guided restoration as a new paradigm for UAV vision.
    
\end{abstract}

\begin{IEEEkeywords}
Image restoration, low-light image enhancement, motion deblurring, unmanned aerial vehicles.
\end{IEEEkeywords}

\section{Introduction}

\begin{figure}[!t]
	\centering
	\includegraphics[width=\linewidth]{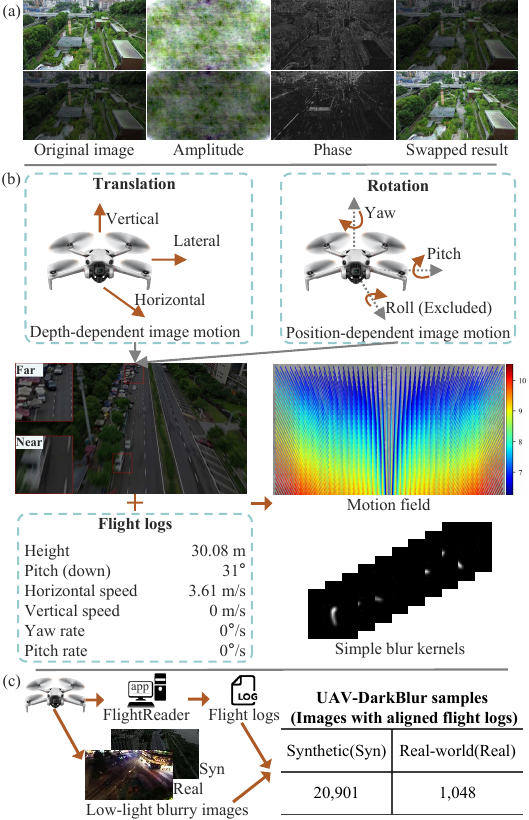}\par
%	\vspace{-0.1cm}
	\caption{(a) Fourier component swapping illustrates complementary amplitude and phase effects. Each result retains the phase of its row and uses the amplitude of the other row. (b) The RGB image and illustrative motion field highlight the spatial variation of motion blur in UAV images. (c) UAV-DarkBlur pairs synthetic and real low-light blurry images with frame-aligned flight logs.}
	\label{fig:motivation}
	\vspace{-0.4cm}
\end{figure}

Unmanned aerial vehicles (UAVs) rely on high-quality images for visual perception in low-altitude remote sensing~\cite{song2023vision} and traffic monitoring~\cite{yuan2025tlsh}. However, captured images often suffer from various distortions (\eg, darkness, motion blur). Among these conditions, nighttime scenes deserve particular attention: longer exposures collect more light but amplify blur from the inherently dynamic nature of UAVs. As a result, darkness and blur are tightly coupled, making it imperative to address both simultaneously.

For low-light enhancement, joint restoration must recover illumination while preserving structural cues for deblurring~\cite{zhou2022lednet,zou2024vqcnir,li2024perceptual}. Fourier representations help distinguish these roles. Following FourierDiff~\cite{lv2024fourier}, component swapping in \cref{fig:motivation}(a) shows that luminance largely follows the amplitude source, while structural sharpness follows the phase source. This motivates amplitude-focused enhancement~\cite{feijoo2025darkir} while retaining phase cues for detail restoration~\cite{liu2025lldnet}. Within amplitude, low frequencies mainly characterize overall luminance, whereas high frequencies affect detail contrast~\cite{tu2025fourier}. Inspired by FDIN~\cite{tian2026frequency}, we therefore separate low- and high-frequency features before modulating their amplitudes, allowing independent adjustment of global luminance and local contrast while retaining phase.

For deblurring, physics-aware methods employ known blur kernels~\cite{xu2014deep,zhang2023infwide,kwon2021controllable,feng2021removing,liu2022udc} or IMU data~\cite{zhang2016combining,rong2024imu,ren2024informer,guo2025uavimu} to guide restoration. The latter estimate blur characteristics from measured motion, providing reliable physical cues that improve restoration. However, using high-rate raw acceleration and angular velocity sequences involves temporal integration and geometric projection, adding computation to prior construction. Consumer UAVs (\eg, the DJI Mini 3) also provide flight logs containing altitude, translational speed, and gimbal orientation, which are processed state variables relevant to spatially varying motion blur.

These logged states offer a more direct basis than raw IMU readings for characterizing the translational and rotational components of the perspective motion field~\cite{torralba2024foundations}. \textbf{Depth-dependent (Translation).} For a fixed motion direction and viewing ray, translational image motion scales with platform speed and inverse scene depth. This explains stronger blur in nearby regions of oblique views in \cref{fig:motivation}(b), where altitude and camera pitch provide depth cues under a ground-plane approximation. \textbf{Position-dependent (Rotation).} Rotational image motion depends on angular velocity and pixel position, independently of scene depth. The horizontal yaw and vertical pitch exhibit distinct spatial variations, calling for separate geometric priors. These dependencies motivate using flight-state parameters to guide spatially adaptive deblurring when low illumination and blur weaken visual evidence.

Based on these observations, we develop UAV-DBIR, which combines frequency-aware enhancement with flight-state-guided deblurring. The encoder uses a Dual-Band Amplitude Modulator (DBAM) to separately modulate low- and high-frequency amplitudes through global and local spectral processing, followed by Low-Rank Denoising (LRD) to suppress amplified noise. In the decoder, a fixed set of directional prototypes encodes blur patterns and orientations, while spatial geometry maps encode relative blur strength from each image's flight states. These complementary priors enable the Geometry Kernel Modulator (GKM) to perform regularized inverse filtering with spatially varying kernel weights.

Evaluating this flight-state-guided approach requires low-light blurry UAV images with synchronized logs. To our knowledge, LOL-Blur~\cite{zhou2022lednet} remains the primary ground-view dataset for joint low-light enhancement and deblurring, but lacks UAV views and motion metadata. Existing IMU-assisted deblurring datasets~\cite{rong2024imu,ren2024informer,guo2025uavimu} do not target this coupled restoration task. We therefore introduce UAV-DarkBlur, which combines synthetic and real UAV images with frame-aligned flight logs, as shown in \cref{fig:motivation}(c).

\begin{figure}[t]
    \centering
    \includegraphics[width=0.88\linewidth]{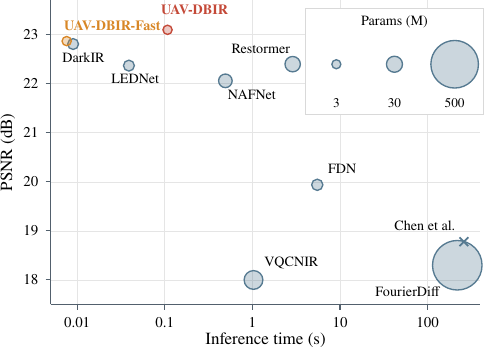}
    \caption{PSNR versus inference time on UAV-DarkBlur-Syn. Marker size encodes the parameter count $P$, and $\times$ denotes the optimization-based baseline.}
    \label{fig:visual_psnr_energy_flops}
    \vspace{-0.3cm}
\end{figure}

The main contributions of this work are as follows:
\begin{itemize}
    \item We propose UAV-DBIR, a lightweight physics-aware network for joint low-light enhancement and deblurring of UAV images. Its Dual-Band Amplitude Modulator (DBAM) independently adjusts global luminance and local contrast, while its Geometry Kernel Modulator (GKM) combines representative blur kernels with complementary geometry maps, both derived from flight-state parameters, for lightweight and effective inverse filtering.
    \item We construct UAV-DarkBlur, the first benchmark for joint low-light enhancement and deblurring of UAV images with frame-aligned flight logs, covering synthetic and real captures across diverse scenes and flight conditions.
    \item Extensive experiments demonstrate that UAV-DBIR achieves superior restoration on UAV-DarkBlur with flight-state priors and tailored designs. On UAV-DarkBlur-Syn, UAV-DBIR achieves the highest PSNR with the fewest parameters among the learned models, while UAV-DBIR-Fast has the shortest inference time (\cref{fig:visual_psnr_energy_flops}).
\end{itemize}

% ######
\section{Related work}
\subsection{UAV vision datasets}
\label{subsec:uav_vision_datasets}
Existing aerial datasets primarily support high-level vision tasks~\cite{hsieh2017drone,yu2020unmanned,zhu2021detection,lyu2020uavid,mandal2020mor,xia2018dota}. Dedicated benchmarks address adverse-weather UAV vision~\cite{feng2024hazydet,chang2024uav}, while simulated datasets facilitate drone detection~\cite{lenhard2025syndronevision} or multimodal flight perception~\cite{fonder2019mid}. Meanwhile, motion-assisted deblurring datasets provide synchronized inertial measurements~\cite{guo2025uavimu,rong2024imu,ren2024informer}. To our knowledge, LOL-Blur~\cite{zhou2022lednet} remains the primary ground-view benchmark dedicated to joint low-light enhancement and deblurring, yet lacks motion metadata. Summarized in \cref{tab:dataset_comparison} and \cref{sec:dataset_comparison}, these resources leave a gap in joint UAV restoration with frame-aligned flight logs.

\subsection{Low-light blur enhancement}
\label{subsec:low_light_blur_enhancement}
Low-light deblurring must account for photometric distortions, motivating saturation-aware~\cite{chen2021blind,chen2021learning} and noise-aware formulations~\cite{sanghvi2022photon}. Joint networks extend restoration to simultaneous enhancement and deblurring~\cite{zhou2022lednet,zou2024vqcnir,li2024perceptual,feijoo2025darkir}. To better distinguish the coupled degradations, Fourier representations separate illumination from structural cues~\cite{lv2024fourier,feijoo2025darkir,tu2025fourier} and support phase-aware feature fusion~\cite{liu2025lldnet}. Related multi-image methods further supplement image evidence with complementary observations~\cite{zhao2022d2hnet,tian2026frequency}.

Beyond image evidence, known blur kernels constrain learned deconvolution~\cite{xu2014deep,zhang2023infwide}, with optical kernel priors also guiding under-display camera restoration~\cite{kwon2021controllable,feng2021removing,liu2022udc}. For camera motion, inertial measurements offer a source of such physical guidance~\cite{zhang2016combining,rong2024imu,ren2024informer,guo2025uavimu}. These methods estimate motion from raw sensor readings, while UAV logs already expose the flight states relevant to aerial blur. These states provide accessible geometric guidance, but their use for joint low-light enhancement and deblurring remains unexplored in the above approaches.

%%%%%%%%%%%%%%%%%%%%

\section{Proposed benchmark: UAV-DarkBlur}
\label{sec:dataset}

\subsection{Data collection}
We collect 254 videos totaling over 17 hours with a DJI Mini 3 at $1920\times1080$ and 30 FPS. Recordings span the second half of 2024 through July 2025 and cover rural, suburban, and urban environments during daytime, evening, and night. Weather conditions include sunny, cloudy, and overcast skies. To reduce repeated content, we manually select frames at non-uniform intervals. The final synthetic and real subsets draw on 133 and 73 source videos, respectively.

\subsection{Data processing}
We adapt the joint-degradation synthesis strategy of LEDNet~\cite{zhou2022lednet}. Specifically, we first darken frame sequences, then use SepConv++~\cite{niklaus2021revisiting} to increase their temporal sampling density eightfold before applying gamma-aware averaging in the linear intensity domain~\cite{nah2017deep} to synthesize motion blur. Gaussian and Poisson noise are then added to approximate acquisition noise. The unmodified middle frame of each sequence serves as the normal-light sharp reference.

Like many consumer UAVs, the DJI Mini 3 automatically records flight logs, which we decode from binary data into readable telemetry using FlightReader. As shown in \cref{fig:motivation}(b), we retain six parameters related to motion blur, namely relative height, gimbal pitch, horizontal speed, vertical speed, and gimbal pitch and yaw angular speeds, while roll is excluded due to the mechanical constraints of the Mini 3. These frame-aligned states offer more interpretable motion and viewing cues than raw IMU measurements and can be directly converted into restoration priors. This formulation establishes a flight-log-guided restoration paradigm distinct from IMU-guided methods~\cite{guo2025uavimu,rong2024imu,ren2024informer}.

%%%%%%%%%%
\begin{table}[t]
	\centering
	\caption{Dataset comparison. Multi refers to multiple resolutions, Joint to low-light enhancement and deblurring, and Motion to paired IMU data or flight logs.}
	\vspace{-0.1cm}
	\label{tab:dataset_comparison}
	\setlength{\tabcolsep}{1.1pt}
	\renewcommand{\arraystretch}{1.150}
	\scriptsize
	\resizebox{\columnwidth}{!}{%
		\begin{tabular}{@{}lcccccc@{}}
			\toprule
			Dataset & Scenario & Samples & Resolution & Task & Motion & Venue \\
			\midrule
			VisDrone\cite{zhu2021detection} & Drone-view & 189,473 & Multi & High-level & $\times$ & TPAMI'22 \\
			HazyDet\cite{feng2024hazydet} & Drone-view & 11,600 & Multi & High-level & $\times$ & TGRS'26 \\
			UAV-Rain1k\cite{chang2024uav} & Drone-view & 1,020 & Multi & Deraining & $\times$ & CVPR'24 \\
			\citet{guo2025uavimu} & Drone-view & - & - & Deblurring & $\checkmark$ & MST'25 \\
			\citet{rong2024imu} & Ground-camera view & 32 & $1280{\times}720$ & Deblurring & $\checkmark$ & TIP'24 \\
			IMU-Image\cite{ren2024informer} & Ground-camera view & 6,624 & $512{\times}512$ & Deblurring & $\checkmark$ & TIP'24 \\
			Mid-Air\cite{fonder2019mid} & Drone-view & $>$420k & $1024{\times}1024$ & High-level & $\checkmark$ & CVPR'19 \\
			LOL-Blur\cite{zhou2022lednet} & Ground-camera view & 12,000 & $1120{\times}640$ & Joint & $\times$ & ECCV'22 \\
			\midrule
			\textbf{UAV-DarkBlur} & Drone-view & \textbf{21,949} & $1920{\times}1080$ & \textbf{Joint} & $\checkmark$ & N/A \\
			\bottomrule
		\end{tabular}
	}
	\vspace{-0.5cm}
\end{table}
%%%%%%%%%%

\subsection{Dataset characteristics}
As summarized in \cref{fig:motivation}(c), UAV-DarkBlur provides synthetic and real low-light blurry UAV images with frame-aligned flight logs for joint enhancement and deblurring. Its synthetic subset, UAV-DarkBlur-Syn, contains 20,901 degraded--reference pairs, with 16,720 for training, 2,090 for validation, and 2,091 for testing. Its real subset, UAV-DarkBlur-Real, contains 1,048 directly captured low-light blurry images without paired sharp references. The two subsets span 20 non-exclusive scene and content categories.

\Cref{sec:acquisition} presents examples from both subsets and details their acquisition and synthesis. Scene statistics, real-world blur patterns, and flight-state distributions are reported in \cref{sec:annotation,sec:real_blur_patterns,sec:flight_priors}.

\begin{figure*}[t]
    \centering
    \includegraphics[width=\linewidth]{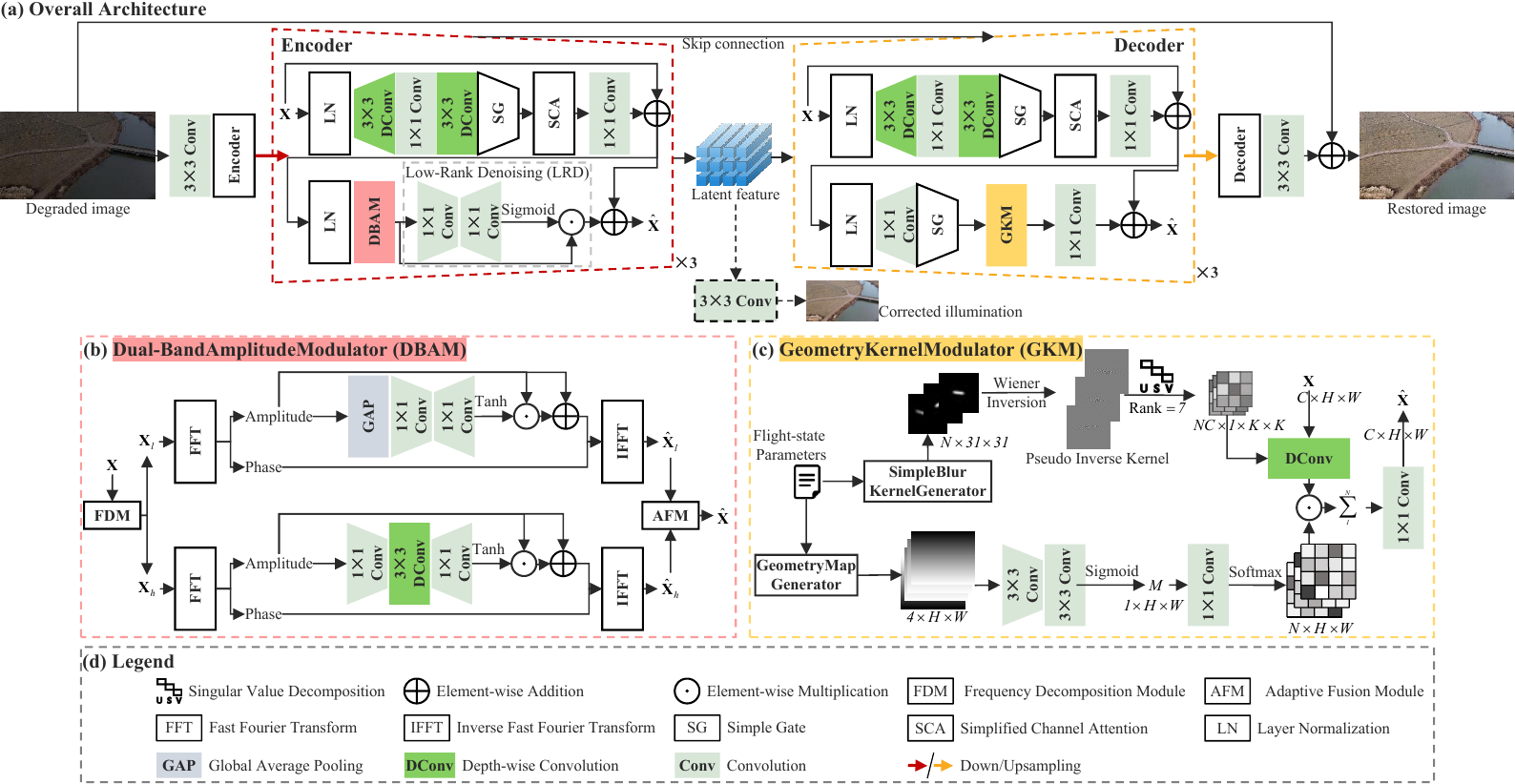}\par
    % \vspace{-0.1cm}
    \caption{Architecture of UAV-DBIR for joint low-light enhancement and deblurring. The core modules are: (b) Dual-Band Amplitude Modulator (DBAM) that independently adjusts global luminance and local contrast, followed by Low-Rank Denoising (LRD) to suppress amplified noise, and (c) Geometry Kernel Modulator (GKM) that combines fixed blur kernels with spatial geometry maps derived from flight states, enabling spatially adaptive inverse filtering.}
    \vspace{-0.3cm}
    \label{fig:architecture}
\end{figure*}

% ######
\section{Method}
\label{sec:method}

UAV images captured under low illumination often suffer from two coupled degradations: severe signal attenuation and spatially variant motion blur. The former reduces signal strength and the signal-to-noise ratio, whereas the latter depends jointly on camera motion, viewing geometry, and scene depth. We address these degradations with UAV-DBIR, a geometry-guided network that combines frequency-aware feature enhancement with spatially adaptive inverse filtering with flight-state priors.

As illustrated in \cref{fig:architecture}, UAV-DBIR uses a four-scale U-shaped framework. A $3\times3$ convolution embeds the degraded image $I_d \in \mathbb{R}^{3\times H\times W}$ into $\mathbb{R}^{C\times H\times W}$, where $C{=}32$. The encoder combines the Dual-Band Amplitude Modulator (DBAM) with Low-Rank Denoising (LRD) to enhance illumination-related features and suppress noise. A side output provides low-light supervision.

The decoder performs spatially adaptive inverse filtering using two complementary priors: directional kernels generated from flight-state parameters and four spatial geometry maps derived from motion magnitudes and viewing geometry. The Geometry Kernel Modulator (GKM) combines inverse-filtering responses of the directional kernels using spatial weights predicted from these maps. A global residual connection produces the restored image $I_{final}$.

\subsection{Encoder}
\label{subsec:encoder}

The encoder learns illumination-robust features through four stages with channel dimensions $C,2C,4C,8C$. Each stage contains one block, and PixelUnshuffle~\cite{shi2016real} is used for downsampling. Each block couples mixing feature extraction with frequency-aware enhancement and denoising through two residual updates:
\begin{equation}
    \label{eq:encoder_block}
    \begin{aligned}
        Y &= X + \beta\,\mathcal{B}_{\mathrm{mix}}\bigl(\operatorname{LN}(X)\bigr), \\
        \hat{X} &= Y + \gamma\,\operatorname{LRD}\!\left(\operatorname{DBAM}\bigl(\operatorname{LN}(Y)\bigr)\right),
    \end{aligned}
\end{equation}
where $\operatorname{LN}$ denotes layer normalization~\cite{ba2016layer}, and $\beta$ and $\gamma$ are learnable channel-wise residual scales.
The mixing feature extraction branch $\mathcal{B}_{\mathrm{mix}}$ follows $\operatorname{DConv}_{3\times3}$--$\operatorname{Conv}_{1\times1}$--$\operatorname{DConv}_{3\times3}$--SG--SCA--$\operatorname{Conv}_{1\times1}$, adapted from NAFNet~\cite{chen2022simple} for efficient extraction with few parameters.
%Details of Simple Gate (SG)~\cite{chen2022simple} and Simplified Channel Attention (SCA)~\cite{chen2022simple} are in \cref{subsec:sg_sca}.

\noindent\textbf{Dual-band amplitude modulator.}
The Dual-Band Amplitude Modulator (DBAM) translates the observations in \cref{fig:motivation}(a) and FDN~\cite{tu2025fourier} into a prior that primarily targets amplitude for illumination recovery. Unlike DarkIR~\cite{feijoo2025darkir}, we modulate low- and high-frequency amplitudes separately in DBAM to allow independent adjustment of global brightness and local contrast, given that low-frequency components are closely associated with illumination, whereas high-frequency components capture fine details.

We adopt the Frequency Decomposition Module (FDM) and Adaptive Fusion Module (AFM) from FDIN~\cite{tian2026frequency} to separate and recombine low- and high-frequency components $X_l$ and $X_h$. Their formulations are provided in \cref{subsec:fdm_afm}. Given the amplitude $\mathcal{A}_i=|\mathcal{F}(X_i)|$ for $i\in\{l,h\}$, DBAM is defined as:
\begin{align}
    &S_l = \tanh[\operatorname{Conv}^{\mathrm{down} \rightarrow \mathrm{up}}_{1\times1}\bigl(\operatorname{GAP}(\mathcal{A}_l)\bigr)], \notag \\
    &S_h = \tanh[\operatorname{Conv}^{\mathrm{up}}_{1\times1}\bigl(\operatorname{DConv}_{3\times3}(\operatorname{Conv}^{\mathrm{down}}_{1\times1}(\mathcal{A}_h))\bigr)], \notag \\
    &\hat{X}_i = \mathcal{F}^{-1}\![\mathcal{F}(X_i)\odot(1+S_i)], \quad i\in\{l,h\}, \notag \\
    &\operatorname{DBAM}(X) = \operatorname{AFM}(\hat{X}_l,\hat{X}_h). \label{eq:dbam}
\end{align}
Here, $\mathcal{F}$ and $\mathcal{F}^{-1}$ denote the fast Fourier transform (FFT) and inverse fast Fourier transform (IFFT), respectively. The low-frequency branch calibrates global luminance with channel-wise gains, while the high-frequency branch refines detail contrast by integrating local amplitudes.
%This locality is spectral rather than spatial. The nonnegative gains $1+S_i$ allow attenuation or amplification without introducing phase rotation.

\noindent\textbf{Low-rank denoising.}
Low-light enhancement may also amplify sensor noise~\cite{li2025robust}. We therefore append a lightweight Low-Rank Denoising module (LRD) after DBAM. LRD projects the feature into a compact channel subspace and reconstructs a multiplicative mask as:
\begin{equation}
    \label{eq:lrd}
    \operatorname{LRD}(X) = X\odot \operatorname{Sigmoid}\bigl(\operatorname{Conv}^{\mathrm{down} \rightarrow \mathrm{up}}_{1\times1}(X)\bigr),
\end{equation}
in turn suppressing unreliable features before they are propagated to the decoder.

\noindent\textbf{Side output.}
We supervise low-light enhancement at the smallest scale, where reduced spatial details emphasize illumination variations~\cite{zhou2022lednet}. The auxiliary side-output head is used only during training and removed at inference. The side output is:
\begin{equation}
    \label{eq:side_output}
    I_{side} = \operatorname{Down}_{bicubic}(I_d) + \operatorname{Conv}_{3\times3}(\hat{X}_b),
\end{equation}
where $\hat{X}_b$ denotes the bottleneck feature and $\operatorname{Down}_{bicubic}$ resizes the input to its spatial resolution, with additional supervision for illumination recovery, thereby enabling the decoder to focus on motion-guided detail restoration.

\subsection{Decoder}
\label{subsec:decoder}

The decoder restores spatial detail through four stages with one block each, using PixelShuffle~\cite{shi2016real} for upsampling and skip connections~\cite{ronneberger2015unet} that concatenate the corresponding encoder features. Each block replaces DBAM and LRD with a Geometry Kernel Modulator (GKM), which combines a fixed directional kernel set with spatial geometry maps derived from the flight states of each input image. The block is formulated as:
\begin{equation}
    \label{eq:decoder_block}
    \begin{aligned}
        Y &= X + \beta\,\mathcal{B}_{\mathrm{mix}}\bigl(\operatorname{LN}(X)\bigr), \\
        Z &= \operatorname{SG}\bigl(\operatorname{Conv}_{1\times1}(\operatorname{LN}(Y))\bigr), \\
        G &= \operatorname{GKM}(Z,M_{\mathrm{prior}},\mathcal{K}), \\
        \hat{X} &= Y + \gamma\,\operatorname{Conv}_{1\times1}(G),
    \end{aligned}
\end{equation}
where $M_{\mathrm{prior}}\in\mathbb{R}^{4\times H\times W}$ contains four spatial geometry maps and $\mathcal{K}$ is a fixed set of $N=9$ representative kernels of size $31\times31$.
%The kernel set encodes motion directions and shapes shared across images, while the geometry maps provide spatial guidance specific to each image.
We first describe these complementary priors and then their integration in GKM.

Both priors use the camera geometry of the DJI Mini 3, whose horizontal and vertical fields of view are estimated as $\mathrm{FOV}_{h}\approx69.7^{\circ}$ and $\mathrm{FOV}_{v}\approx42.8^{\circ}$ from the official specifications under the assumption that video mode preserves the sensor width while cropping vertically~\cite{szeliski2022computer}. Detailed derivations are provided in \cref{subsec:camera_geometry}.

\noindent\textbf{Simple blur kernel generator.}
Motivated by kernel-conditioned restoration~\cite{feng2021removing,liu2022udc,zhang2023infwide}, the Simple Blur Kernel Generator (SBKG) converts recorded flight-state parameters into directional kernel candidates, from which we form a fixed set of representative motion patterns for GKM.

We parameterize a relative image-plane trajectory over normalized exposure time $t\in[-0.5,0.5]$ as:
\begin{equation}
	\label{eq:simple_kernel_trajectory}
	\begin{aligned}
		p_x(t) &= t\Delta t\bigl(
		K_{trans}^{x}\tfrac{v_h}{h}
		+ \tfrac{t}{2}K_{yaw}\omega_{yaw}
		\bigr), \\
		p_y(t) &= t\Delta t\bigl(
		K_{trans}^{y}\tfrac{v_v}{h}
		+ (1+\tfrac{t}{2})K_{pitch}\omega_{pitch}
		\bigr).
	\end{aligned}
\end{equation}
Here, $h$ is altitude, $v_h$ and $v_v$ denote horizontal and vertical speeds, $\omega_{yaw}$ and $\omega_{pitch}$ are angular speeds, and $\Delta t$ is the constant exposure duration. The projection coefficients $K_{trans}^{x}$, $K_{trans}^{y}$, $K_{yaw}$, and $K_{pitch}$ are determined by the image resolution and fields of view. Translation and pitch rotation contribute to the linear displacement, while angular speeds parameterize trajectory curvature. This compact model provides directional candidates rather than an exact reconstruction of motion during exposure.

We sample the trajectory at $N_f$ times $t_k$ and accumulate Gaussian weights~\cite{lindeberg2013scale} on the kernel grid:
\begin{equation}
    \label{eq:kernel_generation}
    K(i,j) \propto \sum\nolimits_{k=1}^{N_f}\exp\bigl(-\tfrac{(i-p_x(t_k))^2+(j-p_y(t_k))^2}{2\sigma^2}\bigr),
\end{equation}
where $(i,j)$ are kernel coordinates and $\sigma$ controls smoothing. Each kernel is normalized to unit sum. Projection coefficients, temporal sampling, and rasterization details are provided in \cref{subsec:simple_kernel_details}.

\begin{figure}[t]
	\centering
	\includegraphics[width=\linewidth]{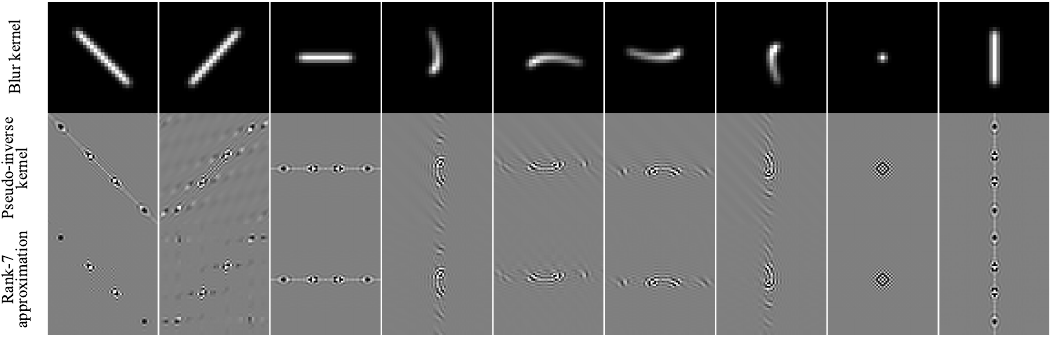}\par
	% \vspace{-0.1cm}
	\caption{Visualization of blur kernels, their pseudo-inverse kernels, and rank-$R$ SVD approximations. The low-rank reconstruction preserves dominant separable structures while attenuating weak high-order oscillations, helping mitigate ringing artifacts.}
	\label{fig:all_pseudo_inverse_rank_7_comparison}
	\vspace{-0.1cm}
\end{figure}

From the generated candidates, we select nine prototypes to form $\mathcal{K}=\{K_n\}_{n=1}^{N}$ with $N=9$ and $K_n\in\mathbb{R}^{31\times31}$, as shown in \cref{fig:all_pseudo_inverse_rank_7_comparison}. This set is fixed and shared across input images, while the geometry maps introduced next control the spatial mixture of its inverse-filtering responses.

%%%%%%%%%
%%%%%%%%%
%%%%%%%%
\begin{figure}[t]
	\centering
	\includegraphics[width=\columnwidth]{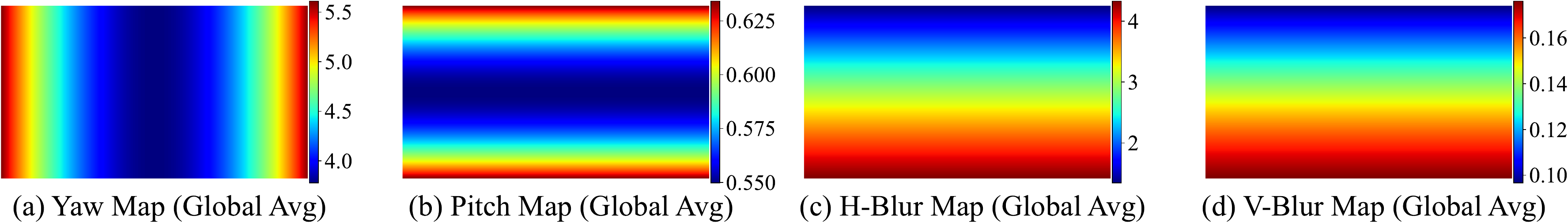}\par
	% \vspace{-0.1cm}
	\caption{Average geometric priors over all 21,949 samples in UAV-DarkBlur-Syn and UAV-DarkBlur-Real, visualizing the distinct spatial maps of UAV rotation and depth-dependent translation encoded by the proposed formulations.}
	\vspace{-0.3cm}
	\label{fig:spatial_priors}
\end{figure}
%%%%%%%%

\noindent\textbf{Geometry map generator.}
The Geometry Map Generator (GMG) constructs four spatial geometry maps from the flight states of each input image. The motion field in \cref{fig:motivation}(b) illustrates the depth dependence of translational blur, with stronger responses in nearby regions. Under a ground-plane assumption~\cite{dewitt2000elements}, altitude and gimbal pitch determine an approximate inverse-depth map, which we weight by horizontal and vertical speed magnitudes to obtain two translation maps.

For rotation, we retain the horizontal yaw component and vertical pitch component from the camera motion field~\cite{torralba2024foundations}. These components are independent of depth and increase quadratically away from the image center along their respective axes. The resulting priors are:
\begin{equation}
    \label{eq:geometry_maps}
    \begin{aligned}
        M_{depth}(y) &\approx \frac{\sin(\theta_{pitch}+\delta_y)}{h}, \\
        M_{trans}^{q}(y) &= |v_q|M_{depth}(y),\quad q\in\{h,v\}, \\
        M_{yaw}(x) &= |\omega_{yaw}|f_x\bigl(1+\tfrac{x^2}{f_x^2}\bigr), \\
        M_{pitch}(y) &= |\omega_{pitch}|f_y\bigl(1+\tfrac{y^2}{f_y^2}\bigr),
    \end{aligned}
\end{equation}
where $x,y\in[-1,1]$ are normalized image coordinates, $\delta_y$ is the row-dependent viewing angle offset, and $f_x,f_y$ are normalized focal lengths. The four output maps $\{M_{yaw},M_{pitch},M_{trans}^{h},M_{trans}^{v}\}$ are concatenated into $M_{\mathrm{prior}}\in\mathbb{R}^{4\times H\times W}$ to guide spatial mixing in GKM.
\Cref{fig:spatial_priors} illustrates the positional and depth-dependent maps, supporting the rationale of \cref{eq:geometry_maps}.
Geometric derivations and the correspondence to the rotational motion field are provided in \cref{subsec:geometry_map_details}.

\noindent\textbf{Geometry kernel modulation.}
%GKM combines the directional kernel set produced by SBKG with the four-channel geometric prior produced by the Geometry Map Generator.
SBKG provides a fixed set of prototypes encoding blur patterns and orientations, while GMG uses motion magnitudes to encode relative blur strength across image locations. Geometry Kernel Modulation~(GKM) integrates these complementary priors through regularized inverse filtering and spatially varying fusion. After cropping the prototypes to $15\times15$, Wiener inversion~\cite{wiener1949extrapolation} converts them into regularized pseudo-inverse kernels to limit noise amplification. Inspired by \citet{xu2014deep}, we then apply truncated singular value decomposition (SVD) to obtain low-rank kernels $\hat{K}_n^{\dagger}\in\mathbb{R}^{15\times15}$. As illustrated in \cref{fig:all_pseudo_inverse_rank_7_comparison}, this approximation preserves dominant structures while attenuating oscillatory components that can induce ringing. Formulations and implementation details are provided in \cref{subsec:inverse_kernel_details}.

The four-channel prior is converted once into a shared scalar blur map, from which each GKM predicts spatial kernel mixing coefficients:
\begin{equation}
    \label{eq:gkm_weights}
    \begin{aligned}
        M &= \sigma\bigl(\operatorname{Conv}_{3\times3}\left(\delta\left(\operatorname{Conv}_{3\times3}(M_{\mathrm{prior}})\right)\right)\bigr), \\
        A &= \operatorname{Softmax}\bigl(\operatorname{Conv}_{1\times1}(M)\bigr),
    \end{aligned}
\end{equation}
where $\delta$ and $\sigma$ denote ReLU and sigmoid, respectively. The weights $A$ are shared across feature channels, and softmax normalizes over the kernel dimension so that $\sum_{n=1}^{N}A_n(p)=1$ at each spatial position $p$.

Given a decoder feature $Z$, GKM first computes the filtered features of all inverse kernels and then performs pixel-wise weighted fusion:
\begin{align}
    R_n &{=} \operatorname{DConv}\bigl(Z;\hat{K}_n^{\dagger}\bigr), \label{eq:gkm} \\
    \operatorname{GKM}(Z,M_{\mathrm{prior}},\mathcal{K}) &{=}
    \operatorname{Conv}_{1\times1}\bigl(\sum\nolimits_{n=1}^{9} A_n\odot R_n\bigr). \notag
\end{align}
By weighting directional inverse-kernel outputs at each pixel, GKM realizes non-uniform filtering without directly predicting a full kernel for each location. The kernel set encodes motion prototypes from the flight logs, while the geometry map guides their spatially varying mixture.

%%%%%%%%%%
\begin{table*}[t]
	\caption{Quantitative comparison on UAV-DarkBlur-Syn (UAV-DBS) and UAV-DarkBlur-Real (UAV-DBR). N/A denotes that the method is optimization-based rather than a trainable neural network. Ours-F denotes the UAV-DBIR-Fast variant. A dash indicates an unreported result. The best and second-best results are highlighted in \textbf{bold} and underlined, respectively.}
	 \vspace{-0.1cm}
	\label{tab:tb_all_uavdb}
	\centering
	\setlength{\tabcolsep}{0.4mm}
	\renewcommand{\arraystretch}{1}
	\fontsize{8}{10}\selectfont
	\begin{tabular}{@{}llcccccccccc@{}}
		\toprule
		Group & Metric & NAFNet~\cite{chen2022simple}
		& Restormer~\cite{zamir2022restormer}
		& \citet{chen2021blind}
		& LEDNet~\cite{zhou2022lednet}
		& VQCNIR~\cite{zou2024vqcnir}
		& FourierDiff~\cite{lv2024fourier}
		& DarkIR~\cite{feijoo2025darkir}
		& FDN~\cite{tu2025fourier}
		& Ours-F & Ours \\
		\midrule
		\multirow{3}{*}{Efficiency}
		& $P$~(M)$\downarrow$  & 17.11 & 26.13 & N/A & 7.41 & 47.854 & 547.556 & 7.35 & 8.444 & \underline{3.44} & \textbf{3.38} \\
		& MACs~(G)$\downarrow$ & 16.10 & 144.25 & N/A & 34.58 & 172.81 & 110,911.00 & 15.64 & 66.05 & \textbf{9.21} & \underline{9.32} \\
		& Time~(s)$\downarrow$ & 0.492 & 2.883 & 259.687 & 0.039 & 1.030 & 218.000 & \underline{0.009} & 5.502 & \textbf{0.0076} & 0.108 \\
		
		\midrule
		\multirow{2}{*}{\shortstack[l]{UAV-DBS}}
		& PSNR~(dB)$\uparrow$ & 22.06 & 22.40 & 18.78 & 22.37 & 18.00 & 18.30 & 22.81 & 19.94 & \underline{22.87} & \textbf{23.10} \\
		& MS-SSIM$\uparrow$   & 0.814 & 0.827 & 0.769 & 0.818 & 0.713 & 0.753 & \textbf{0.834} & 0.797 & 0.831 & \underline{0.833} \\
		\midrule
		
		\multirow{2}{*}{\shortstack[l]{UAV-DBR}}
		& NIQE$\downarrow$    & 4.712 & 5.015 & 4.977 & 5.120 & \textbf{3.528} & 4.325 & 4.519 & 4.944 & 4.098 & \underline{3.979} \\
		& BRISQUE$\downarrow$ & \textbf{17.113} & 30.259 & 40.311 & 24.599 & \underline{18.824} & 35.707 & 30.571 & 54.118 & 26.492 & 26.988 \\
		\midrule
		\multicolumn{2}{l}{Venue} & ECCV'22 & CVPR'22 & CVPR'21 & ECCV'22 & AAAI'24 & CVPR'24 & CVPR'25 & TIP'25 & -- & -- \\
		\bottomrule
	\end{tabular}
	\vspace{-0.3cm}
\end{table*}
%%%%%%%%%%

\subsection{Loss function}
\label{subsec:loss}

We supervise both the final restored image and the bottleneck side output using the Charbonnier loss~\cite{charbonnier1994two}, with the overall objective defined as:
\begin{equation}
	\label{eq:total_loss}
	\begin{aligned}
		\mathcal{L}_{c}(A,B) &= \bigl(\|A-B\|_2^2 + \epsilon^2\bigr)^{\frac{1}{2}}, \\
		\mathcal{L}_{total} &= \lambda_{1}\mathcal{L}_{c}(I_{final}, I_{gt}) + \lambda_{2}\mathcal{L}_{c}(I_{side}, I_{gt}^{\downarrow}),
	\end{aligned}
\end{equation}
where $\epsilon=10^{-6}$ ensures numerical stability, and $\lambda_{1}=1.0, \lambda_{2}=0.5$ are balancing weights. $I_{final}$ and $I_{side}$ denote the final restoration and bottleneck enhancement outputs, while $I_{gt}^{\downarrow}$ is the downsampled ground-truth image.

% ######
\section{Experiments}
We first present quantitative and qualitative comparisons on the synthetic and real-world subsets of UAV-DarkBlur, followed by an analysis of prior-construction efficiency. We then conduct ablation studies on UAV-DarkBlur-Syn to examine the restoration modules, kernel regularization, auxiliary supervision, geometric priors and flight states.

\subsection{Experimental settings}

\noindent\textbf{Implementation details.}
Implemented in PyTorch, our network is trained for 300K iterations on two NVIDIA RTX 3090 GPUs with a batch size of 8 per GPU and $384\times384$ random crops. We optimize using AdamW ($\beta_1=0.9$, $\beta_2=0.999$, weight decay $10^{-4}$) with a cosine annealing learning rate decaying from $10^{-3}$ to $10^{-7}$. The baselines in \cref{tab:tb_all_uavdb} cover general restoration~\cite{chen2022simple,zamir2022restormer}, joint low-light enhancement and deblurring~\cite{zhou2022lednet,zou2024vqcnir,lv2024fourier,feijoo2025darkir,tu2025fourier}, and optimization-based deblurring~\cite{chen2021blind}. We retrain all learnable baselines on UAV-DarkBlur-Syn using their official implementations and respective hyperparameters.

\noindent\textbf{Datasets and Metrics.}
UAV-DarkBlur-Syn contains 20,901 aligned image pairs, including 16,720 training, 2,090 validation, and 2,091 test pairs. We report PSNR~\cite{huynh2008scope} and MS-SSIM~\cite{wang2003multiscale} on its test set. To assess transfer from synthetic degradations to real UAV captures, models trained on this subset are directly evaluated without fine-tuning on UAV-DarkBlur-Real, which contains 1,048 real low-light blurry images. We evaluate these results using NIQE~\cite{mittal2012making} and BRISQUE~\cite{mittal2012no}, computed with pyiqa, where lower values indicate better scores under these no-reference criteria. We also report trainable parameters ($P$, in millions), multiply-accumulate operations (MACs, in billions), and inference time (in seconds). For UAV-DBIR and its ablation variants, $P$ excludes the training-only side-output head.

%%%%%%%%
\begin{figure}[t]
	\centering
	\includegraphics[width=\linewidth]{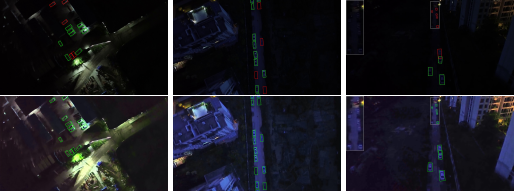}\par
	 \vspace{-0.1cm}
	\caption{Vehicle detection on UAV-DarkBlur-Real.
		%    	The top and bottom rows show original inputs and UAV-DBIR results, respectively.
		Green boxes indicate vehicle detections, while red boxes mark vehicles missed before restoration but detected afterward.}
	\label{fig:visual_real_detection}
	\vspace{-0.3cm}
\end{figure}
%%%%%%%%%%

%%%%%%%%%%
\begin{figure*}[t]
	\centering
	\includegraphics[width=\linewidth]{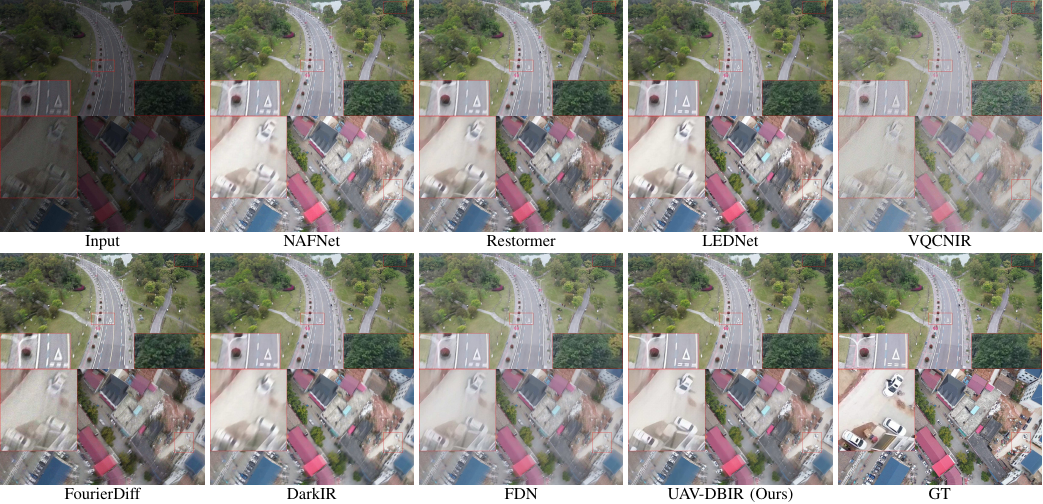}\par
	 \vspace{-0.1cm}
	\caption{Qualitative comparisons on UAV-DarkBlur-Syn.
		%    	under motion blur induced by rapid forward translation and yaw rotation.
		UAV-DBIR recovers sharper structures and finer details in both near and distant regions under translational motion, while more effectively resolving severe, image-wide blur caused by yaw rotation.} 
	%    Zoomed-in regions highlight the improved restoration of road markings, foliage, and vehicle boundaries compared with competing methods.}
%	\vspace{-0.3cm}
\label{fig:visual_uavdb_s}
\end{figure*}
%%%%%%%%%%

\subsection{Comparison with state-of-the-art methods}

\noindent\textbf{Results on UAV-DarkBlur-Syn.}
As shown in \cref{tab:tb_all_uavdb}, UAV-DBIR achieves the highest PSNR of 23.10\,dB. It improves PSNR over DarkIR, Restormer, and LEDNet by 0.29, 0.70, and 0.73\,dB, respectively. These results support the effectiveness of the proposed restoration framework for UAV images. \Cref{fig:visual_uavdb_s} provides complementary visual comparisons under forward translation and yaw rotation. In the highlighted regions, UAV-DBIR recovers clearer road markings, foliage, and vehicle boundaries, with improved detail restoration in both near and distant regions.

\begin{figure*}[t]
	\centering
	\includegraphics[width=\linewidth]{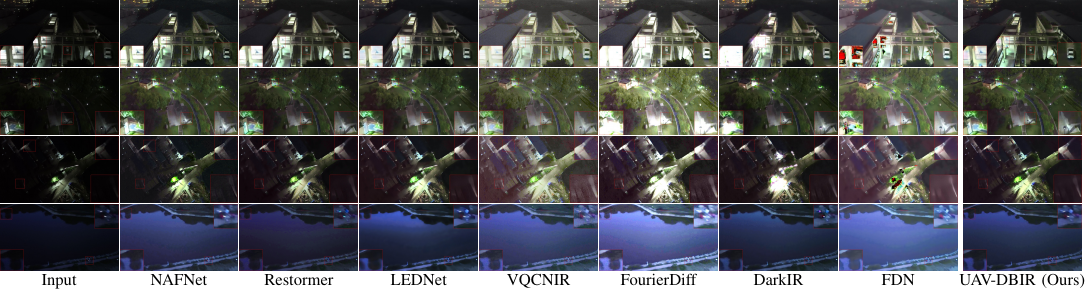}\par
	 \vspace{-0.1cm}
	\caption{Qualitative comparisons on UAV-DarkBlur-Real across viewpoints and illumination levels. UAV-DBIR produces natural enhancement and clearer local structures while suppressing noise, without conspicuous overexposure or restoration artifacts.}
	\label{fig:visual_uavdb_r}
	\vspace{-0.3cm}
\end{figure*}

\noindent\textbf{Results on UAV-DarkBlur-Real.}
UAV-DBIR obtains a NIQE of 3.979 and a BRISQUE of 26.988 on UAV-DarkBlur-Real. Its NIQE ranks second among the compared methods, and both scores improve over DarkIR, underscoring its competitive generalization to real UAV images. Across the viewing angles and illumination levels shown in \cref{fig:visual_uavdb_r}, UAV-DBIR improves visibility and reduces blur while maintaining natural brightness. The enlarged regions reveal clearer local structures and effective noise suppression, without conspicuous overexposure or restoration artifacts. Visible noise in the degraded inputs also motivates incorporating noise into the synthetic degradation pipeline. Together, the quantitative and visual comparisons demonstrate competitive restoration on real UAV images.

%%%%%%%%%%

\begin{table}[t]
	\centering
	\caption{Per-sample prior construction time at $1024\times1024$. The comparison measures the conversion of recorded sensor data into usable priors, excluding image restoration.}
	\label{tab:prior_efficiency}
	\setlength{\tabcolsep}{6pt}
	\renewcommand{\arraystretch}{1}
	\fontsize{8}{10}\selectfont
	\begin{tabular}{lccc}
		\toprule
		Method & \citet{rong2024imu} & INformer~\cite{ren2024informer} & UAV-DBIR (ours) \\
		\midrule
		Input & IMU & IMU & Flight log \\
		Time (ms) & 2.731 & 17.814 & \textbf{1.590} \\
		\bottomrule
	\end{tabular}
	\vspace{-0.3cm}
\end{table}

%%%%%%%%%%%

\noindent\textbf{Downstream vehicle detection.}
We apply the official YOLOv8s-OBB model pretrained on DOTA-v1.0 to real-world images before and after restoration. \Cref{fig:visual_real_detection} shows that several vehicles missed in the original inputs are detected in the images restored by UAV-DBIR. These qualitative observations suggest that UAV-DBIR can facilitate downstream detection under real low-light conditions.

\noindent\textbf{Model complexity and inference time.}
UAV-DBIR has the smallest parameter count among the learned models in \cref{tab:tb_all_uavdb}. Compared with DarkIR, it reduces the parameters and MACs by 54.0\% and 40.4\%, respectively, while improving PSNR by 0.29\,dB. Its inference time of 0.108\,s exceeds those of DarkIR (0.009\,s) and LEDNet (0.039\,s). UAV-DBIR-Fast retains geometry-guided deblurring and achieves 22.87\,dB in 0.0076\,s, offering higher PSNR and lower inference latency than both methods.

\subsection{Prior construction}
\label{subsec:prior_efficiency}

\Cref{tab:prior_efficiency} compares per-sample prior construction time at $1024\times1024$. We evaluate the two IMU-based pipelines on the \texttt{calib-cam1} sequence from TUM VI~\cite{schubert2018vidataset}. UAV-DBIR constructs its priors directly from frame-aligned flight states and takes 1.590\,ms per sample, the lowest time among the three implementations, indicating the efficiency of directly using frame-aligned flight states for geometric guidance.

\subsection{Ablation study}
\label{subsec:ablation}

\Cref{tab:tb_ablation} compares variants trained separately with the same settings. The full model A4 serves as the reference for the kernel and supervision variants in group B, the geometry maps in group C, and the random flight states in D1.

\noindent\textbf{Module configurations.}
DBAM and LRD (A1) improve PSNR by 0.25\,dB over the baseline, supporting the joint treatment of illumination degradation and noise. Introducing GKM into this configuration yields A4 with a further 0.25\,dB gain, highlighting the complementary contribution of flight-state-guided deblurring. The additional 0.15\,dB gain from A3 to A4 further supports incorporating denoising alongside enhancement and deblurring.
Notably, A2 retains GKM and achieves 22.87 dB in 7.6 ms, enabling low-latency restoration with flight-state guidance.
%The full model exceeds the baseline by 0.50\,dB and 0.013 MS-SSIM while using 0.51\,M fewer parameters.

\noindent\textbf{Kernel regularization and supervision.}
Removing SVD truncation while retaining Wiener inversion (B1) lowers PSNR and MS-SSIM by 0.08\,dB and 0.002, respectively, at the same parameter count, supporting the contribution of low-rank kernel regularization. Removing the side loss (B2) causes larger drops of 0.33\,dB and 0.009 at the same inference parameter count, highlighting the value of intermediate enhancement supervision for final restoration.

%%%%%%%%
\begin{table}[t]
	\centering
	\caption{Ablation study on UAV-DarkBlur-Syn. We adjust the number of modules in selected variants to keep their parameter counts comparable, reducing the influence of model size.}
	 \vspace{-0.1cm}
	\label{tab:tb_ablation}
	\setlength{\tabcolsep}{2pt}
	\fontsize{8}{10}\selectfont
	\begin{tabularx}{\columnwidth}{@{}l>{\raggedright\arraybackslash}Xcccc@{}}
		\toprule
		ID & Configuration & $P$(M)$\downarrow$ & PSNR$\uparrow$ & MS-SSIM$\uparrow$ & Time(s) \\
		\midrule
		A0 & Baseline & 3.89 & 22.60 & 0.820 & 0.0051\\
		A1 & +DBAM+LRD & 3.83 & 22.85 & 0.829  & 0.1035 \\
		A2$^\dagger$ & +GKM & 3.44 & 22.87 & 0.831 & 0.0076 \\
		A3 & +DBAM+GKM & 3.34 & 22.95 & 0.831 & 0.1034 \\
		\textbf{A4} & \textbf{UAV-DBIR} & 3.38 & 23.10 & 0.833 & 0.1076 \\
		\midrule
		B1 & w/o SVD truncation & \multirow{2}{*}{3.38} & 23.02 & 0.831 & 0.1073 \\
		B2 & w/o side loss & & 22.77 & 0.824 & 0.1103 \\
		\midrule
		C1 & w/o geometry prior &\multirow{5}{*}{3.38} & 22.80 & 0.827 & 0.1094 \\
		C2 & Uniform depth &  & 22.90 & 0.829 & 0.1092 \\
		C3 & w/o translation maps &  & 22.91 & 0.830 & 0.1090 \\
		C4 & w/o pitch map &  & 22.89 & 0.827 & 0.1095 \\
		C5 & w/o yaw map &  & 22.84 & 0.828 & 0.1079 \\
		\midrule
		D1 & Random flight states & 3.38 & 22.75 & 0.826 & 0.1076 \\
		\bottomrule
		\multicolumn{6}{l}{\scriptsize
			$^\dagger$ UAV-DBIR-Fast.}
		%        and Ours-fast in \cref{tab:tb_all_uavdb}.}
\end{tabularx}
\vspace{-0.2cm}
\end{table}

\begin{figure}[t]
	\centering
	\includegraphics[width=\columnwidth]{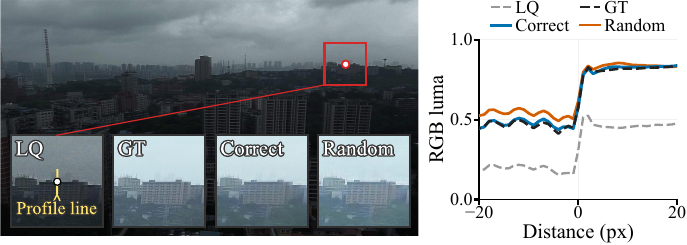}\par
	 \vspace{-0.1cm}
	\caption{Effect of flight state parameters on UAV-DBIR. Correct and Random denote results obtained with recorded and randomized parameters, respectively. The matched crops and corresponding intensity profiles show that recorded parameters yield facade brightness and local structure closer to the ground truth.}
	\label{fig:flight_state_ablation}
	\vspace{-0.3cm}
\end{figure}
%%%%%%%%

\noindent\textbf{Geometry-map variants.}
Group C varies only the geometric conditioning. Replacing all geometry maps with constants (C1) reduces PSNR by 0.30\,dB relative to A4, highlighting the complementary contribution of spatial guidance. Uniform inverse depth (C2) and removing the translation maps (C3) incur losses of 0.20 and 0.19\,dB, respectively, supporting depth-dependent translational conditioning. Among C2--C5, disabling the yaw map (C5) causes the largest drop of 0.26\,dB, whereas disabling the pitch map (C4) yields the largest MS-SSIM decrease of 0.006. C4 retains the pitch angle used for depth estimation. Together, these results corroborate the contribution of each geometric conditioning component to restoration within GKM.

\noindent\textbf{Effect of flight state parameters.}
For each image in D1, we independently sample all six flight state parameters within their observed ranges during both training and testing. The ranges are $h{\in}[7.07,120.27]$\,m, $\theta_{pitch}{\in}[0^\circ,90^\circ]$, $v_h{\in}[0,16.01]$\,m/s, $v_v{\in}[-3.00,3.50]$\,m/s, $\omega_{yaw}{\in}[-71.89,130.65]$\,deg/s, and $\omega_{pitch}{\in}[-24.64,29.38]$\,deg/s. Using the recorded parameters (A4) improves PSNR by 0.35\,dB over D1 (\cref{tab:tb_ablation}). As shown in \cref{fig:flight_state_ablation}, recorded parameters better preserve facade brightness and local structure, with intensity profiles closer to the ground truth near the roofline.

\section{Conclusion}
We construct UAV-DarkBlur, the first benchmark for joint low-light enhancement and deblurring of UAV images, comprising synthetic and real captures with frame-aligned flight logs. Building on this benchmark, we propose UAV-DBIR, a compact physics-aware network that combines dual-band amplitude modulation and low-rank denoising with geometry-guided inverse filtering. Its complementary directional prototypes and spatial geometry maps incorporate flight-state priors to address spatially varying motion blur. Experiments demonstrate superior restoration on UAV-DarkBlur, while ablation studies validate the effectiveness of the flight-state priors and tailored designs. These contributions suggest a flight-state-guided restoration paradigm for UAV vision, distinct from existing IMU-assisted approaches. Future work will investigate robustness to telemetry uncertainty and evaluate inference latency on onboard hardware.

%\section{LLM Usage Statement}
%OpenAI ChatGPT was used to provide reviewer-style feedback on the manuscript and to assist in editing and refining author-written text and figures. No LLMs or generative AI tools were used for related work and citations, code and implementation, experiments, data preparation, or research ideas, hypotheses, claims, and conclusions. The authors take full responsibility for all submitted content.

\appendices
\crefalias{section}{appendix}
\crefalias{subsection}{appendix}

\section{Dataset comparison}
\label{sec:dataset_comparison}

\Cref{tab:dataset_comparison_full} expands the comparison, with simulated UAV data and joint restoration datasets listed separately. Motion metadata distinguishes measured IMU data, simulated IMU data, and frame-aligned flight logs. The VisDrone total combines still images and video frames. UAV-DarkBlur fills the gap in joint restoration of UAV images with frame-aligned flight logs.

%%%
\begin{table*}[t]
	\caption{Comparison of aerial vision, motion-assisted deblurring, and joint restoration datasets. Motion metadata includes synchronized inertial measurements and flight logs. Sim. denotes simulated data, Syn. denotes synthetically degraded images, and Hybrid combines synthetic and real data. Multi indicates multiple image resolutions. SOT and MOT denote single- and multi-object tracking, respectively.}
	\vspace{-0.1cm}
	\label{tab:dataset_comparison_full}
	\centering
	\setlength{\tabcolsep}{2pt}
	\renewcommand{\arraystretch}{1}
	\fontsize{8}{10}\selectfont
	\begin{tabularx}{\textwidth}{@{}>{\raggedright\arraybackslash}p{2.2cm}cc>{\centering\arraybackslash}p{2.70cm}>{\centering\arraybackslash}p{1.45cm}>{\raggedright\arraybackslash}X>{\centering\arraybackslash}p{1.10cm}l@{}}
		\toprule
		Dataset & Scenario & Data & Samples & Resolution & Task / degradation & Metadata & Venue \\
		\midrule
		\multicolumn{8}{@{}l}{\textit{Aerial datasets for high-level vision}} \\
		CARPK~\cite{hsieh2017drone} & Drone-view & Real & 1,448 images & $1280{\times}720$ & Vehicle counting and localization & -- & ICCV'17 \\
		UAVDT~\cite{yu2020unmanned} & Drone-view & Real & $\sim$80k frames & $1024{\times}540$ & Detection, SOT, and MOT & -- & IJCV'20 \\
		VisDrone~\cite{zhu2021detection} & Drone-view & Real & 10,209 images + 179,264 frames & Multi & Detection and tracking & -- & TPAMI'22 \\
		UAVid~\cite{lyu2020uavid} & Drone-view & Real & 300 images & Multi & Semantic segmentation & -- & JPRS'20 \\
		MOR-UAV~\cite{mandal2020mor} & Drone-view & Real & 10,948 frames & Multi & Moving-object recognition & -- & ACM MM'20 \\
		DOTA~\cite{xia2018dota} & Satellite view & Real & 2,806 images & Multi & Oriented object detection & -- & CVPR'18 \\
		\midrule
		\multicolumn{8}{@{}l}{\textit{Single-degradation UAV datasets}} \\
		HazyDet~\cite{feng2024hazydet} & Drone-view & Hybrid & 11k pairs + 600 images & Multi & Object detection under haze & -- & TGRS'26 \\
		UAV-Rain1k~\cite{chang2024uav} & Drone-view & Syn. & 1,020 pairs & Multi & Raindrop removal & -- & CVPR'24 \\
		\midrule
		\multicolumn{8}{@{}l}{\textit{Motion-assisted deblurring datasets}} \\
		\citet{guo2025uavimu} & Drone-view & Real & - & - & UAV motion deblurring & IMU & MST'25 \\
		\citet{rong2024imu} & Ground-camera view & Real & 32 images & $1280{\times}720$ & Camera-shake deblurring & IMU & TIP'24 \\
		IMU-Image~\cite{ren2024informer} & Ground-camera view & Syn. & 6,624 pairs & $512{\times}512$ & Camera-shake deblurring & IMU & TIP'24 \\
		\midrule
		\multicolumn{8}{@{}l}{\textit{Simulated UAV datasets}} \\
		Mid-Air~\cite{fonder2019mid} & Drone-view & Sim. & $>$420k frames & $1024{\times}1024$ & SLAM, depth, and segmentation & IMU & CVPR'19 \\
		SynDroneVision~\cite{lenhard2025syndronevision} & Drone-target view & Sim. & 140,038 frames & Multi & Drone-target detection & -- & WACV'25 \\
		\midrule
		\multicolumn{8}{@{}l}{\textit{Joint restoration datasets}} \\
		LOL-Blur~\cite{zhou2022lednet} & Ground-camera view & Syn. & 12,000 pairs & $1120{\times}640$ & Joint low-light enhancement and deblurring & -- & ECCV'22 \\
		
		\textbf{UAV-DarkBlur} & Drone-view & Hybrid & 20,901 pairs + 1,048 images & $1920{\times}1080$ & Joint low-light enhancement and deblurring & Flight logs & -- \\
		\bottomrule
	\end{tabularx}
	\vspace{-0.3cm}
\end{table*}
%%%

\section{Dataset construction}
\label{sec:acquisition}

\begin{figure}[t]
    \centering
    \includegraphics[width=\linewidth]{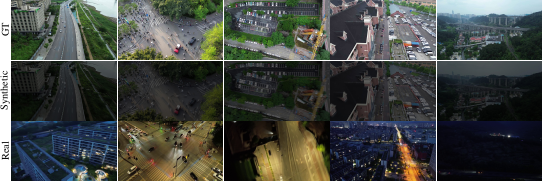}\par
    \vspace{-0.1cm}
    \caption{Examples from UAV-DarkBlur. The top and middle rows show sharp references and their synthetic low-light blurry counterparts. The bottom row shows real captures.}
    \label{fig:visual_example_UAVDB}
    \vspace{-0.1cm}
\end{figure}

\Cref{fig:visual_example_UAVDB} illustrates the two subsets. For UAV-DarkBlur-Syn, the sharp center frame of each source sequence provides a reference for its synthetic degradations. For UAV-DarkBlur-Real, we select low-light blurry frames directly from flight videos.

%%%
%%%

\subsection{Video acquisition}

During data collection, the DJI Mini 3 flew nearly 260\,km and recorded 254 videos totaling 17~h 33~min 27.69~s. As shown in \cref{tab:acquisition}, the recordings span all four seasons, capturing seasonal variation across scenes.

\subsection{Frame selection}

We manually select frames at non-uniform intervals to reduce repeated scene content. For UAV-DarkBlur-Syn, each selected center frame defines a local sequence for blur synthesis, as detailed in \cref{sec:synthesis}. UAV-DarkBlur-Real uses directly captured low-light blurry frames.

Of the 254 recordings, 133 contributed frames to UAV-DarkBlur-Syn and 73 to UAV-DarkBlur-Real. The remaining 48 contributed no selected frames. The resulting dataset sizes and annotation statistics are summarized in \cref{tab:dataset_summary}.

\subsection{Flight logs}

The DJI Fly application records encoded DJI TXT flight logs, which we decode with FlightReader into timestamped CSV telemetry. Our exports contain 195 columns sampled at 0.1\,s intervals, including relative height, aircraft speed, aircraft and gimbal attitudes, and camera state. The \texttt{CAMERA.isVideo} flag identifies the intervals corresponding to individual video recordings.

The exported telemetry is synchronized to the recorded video through \texttt{OSD.flyTime [s]}. We linearly resample scalar measurements to the video rate of 30\,fps. Relative height is converted from feet to meters. Horizontal and vertical speeds are converted from miles per hour to meters per second. Gimbal yaw is unwrapped before interpolation to maintain continuity across $360^\circ$ and $0^\circ$.

%%%
\begin{table}[t]
	\caption{Video acquisition inventory before frame selection. Counts and cumulative durations include daytime and nighttime recordings. Durations are reported as h:mm:ss.ss.}
	\vspace{-0.1cm}
	\label{tab:acquisition}
	\centering
	\fontsize{8}{10}\selectfont
	\begin{tabular}{lrr}
		\toprule
		Recording period & Videos & Duration \\
		\midrule
		Second half of 2024 & 23 & 1:46:55.38 \\
		January 2025 & 43 & 2:18:15.83 \\
		February--March 2025 & 32 & 1:05:01.10 \\
		April 2025 & 78 & 4:43:47.56 \\
		May 2025 & 66 & 6:09:07.86 \\
		June--July 2025 & 12 & 1:30:19.96 \\
		\midrule
		Total & 254 & 17:33:27.69 \\
		\bottomrule
	\end{tabular}
	\vspace{-0.1cm}
\end{table}

%%%
\begin{figure*}[!t]
	\centering
	\includegraphics[width=\textwidth]{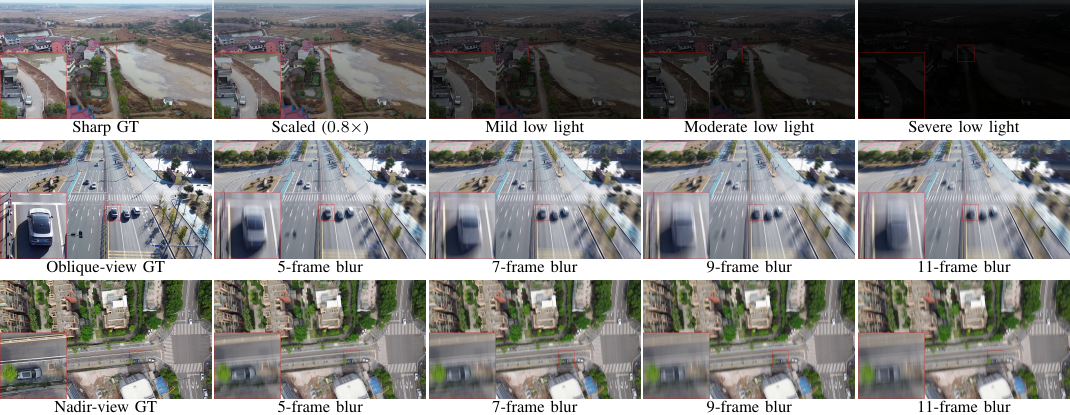}\par
	\vspace{-0.1cm}
	\caption{Representative stages of synthetic degradation. The first row shows a sharp reference, global brightness scaling, and mild, moderate, and severe EC-Zero-DCE outputs corresponding to exposure ranges $[0.2,0.3]$, $[0.1,0.2]$, and $[0.05,0.1]$, respectively. The second and third rows show gamma-aware motion blur synthesis for oblique and nadir views using 5, 7, 9, and 11 source frames. Red boxes and enlarged insets highlight local changes.}
	\label{fig:synthesis_samples}
	\vspace{-0.3cm}
\end{figure*}
%%%

\begin{table}[t!]
	\caption{Final dataset and scene-annotation statistics. Label associations count all image--category assignments, and their average gives the mean number of labels per image.}
	\label{tab:dataset_summary}
	\vspace{-0.1cm}
	\centering
	\fontsize{8}{10}\selectfont
	\begin{tabular}{lcc}
		\toprule
		\multirow{2}{*}{Quantity} & UAV-DarkBlur & UAV-DarkBlur \\
		& -Syn & -Real \\
		\midrule
		Image pairs / images & 20,901 & 1,048 \\
		Source videos & 133 & 73 \\
		Scene categories & 19 & 18 \\
		Image--scene label associations & 37,971 &1,986  \\
		Mean scene labels per image & 1.817 & 1.895 \\
		\bottomrule
	\end{tabular}
	\vspace{-0.3cm}
\end{table}
%%%

The CSV provides relative height $h$, horizontal speed $v_h$, vertical speed $v_v$, and gimbal pitch, expressed as the downward angle $\theta_{pitch}$ in the geometric model. We derive gimbal yaw and pitch angular speeds, $\omega_{yaw}$ and $\omega_{pitch}$, from the synchronized angle sequences using a second-order Savitzky--Golay derivative over a centered 15-frame window. These six quantities form the frame-aligned flight states used by UAV-DBIR. The exported \texttt{GIMBAL.roll} field remains zero throughout our recordings, consistent with the stabilized gimbal, so roll is excluded.

\subsection{Degradation synthesis}
\label{sec:synthesis}

Following the pipeline of LEDNet~\cite{zhou2022lednet}, we extract clips of $N_f\in\{5,7,9,11\}$ source frames and retain the unmodified middle frame as the normal-light sharp reference $I_{gt}$. Longer windows integrate more UAV and scene motion.

The product of four temporal windows and three exposure ranges defines up to 12 degradation variants for one ground-truth frame. A center frame produces all 12 variants when every temporal window is available and passes dataset filtering. Otherwise, only its valid windows are retained. This protocol yields the final 20,901 synthetic pairs. \Cref{fig:synthesis_samples} shows progressively darker images as the target exposure decreases and stronger blur as the temporal window grows, illustrating the range of degradation severity covered by the synthesis pipeline.

\noindent\textbf{Low-light synthesis.}
Before learned darkening, each selected frame is globally scaled by 0.8 to reduce overly bright source content. We then apply the pretrained EC-Zero-DCE~\cite{zhou2022lednet} to every frame in the clip. The exposure target is sampled from $[0.05,0.1]$, $[0.1,0.2]$, or $[0.2,0.3]$ for severe, moderate, or mild low-light conditions, respectively. The sampled value is shared across the clip to maintain temporal illumination consistency.

EC-Zero-DCE predicts a spatially adaptive, exposure-conditioned luminance transformation. Pixels with normalized luminance above 0.97 retain their original luminance as the conditioning value, preserving bright structures after the global scaling step.

\noindent\textbf{Motion blur and noise.}
To reduce discontinuous trails from sparse temporal sampling, we use SepConv++~\cite{niklaus2021revisiting} for $8\times$ temporal interpolation of the selected frame sequences.

We form the blurred observation using gamma-aware exposure integration~\cite{nah2017deep}. Let $\hat{S}[i]\in[0,1]$ denote the $i$-th interpolated, darkened sRGB frame and $N_{\mathrm{int}}$ the number of interpolated frames. With $g(x)=x^{1/\gamma_{\mathrm{CRF}}}$ and $\gamma_{\mathrm{CRF}}=2.2$, we average the recovered linear signals and map the result back to sRGB:
\begin{equation}
    \begin{aligned}
        S[i] &= g^{-1}\!\bigl(\hat{S}[i]\bigr)=\hat{S}[i]^{\gamma_{\mathrm{CRF}}}, \\
        B_{\mathrm{linear}} &= \tfrac{1}{N_{\mathrm{int}}}\sum\nolimits_{i=0}^{N_{\mathrm{int}}-1} S[i], \\
        B &= g\!\bigl(B_{\mathrm{linear}}\bigr)=B_{\mathrm{linear}}^{1/\gamma_{\mathrm{CRF}}}.
    \end{aligned}
    \label{eq:gamma_aware_blur}
\end{equation}
And we add Gaussian and Poisson noise to the blurred RGB image $B$ to obtain the degraded image $I_d$. The pair $(I_d,I_{gt})$ forms one supervised restoration sample.

%%%
\begin{figure}[!t]
	\centering
	\includegraphics[width=\linewidth]{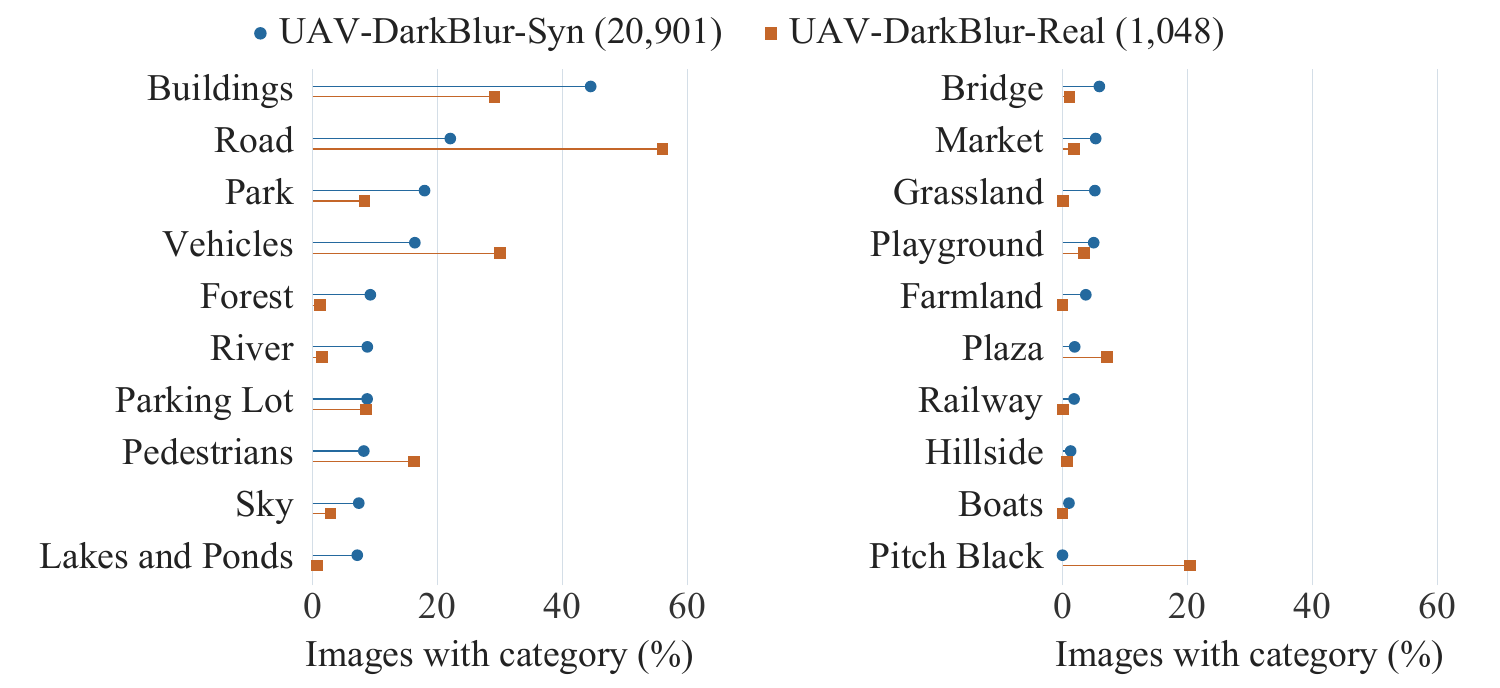}\par
	\vspace{-0.1cm}
	\caption{Coverage of the 20 consolidated scene categories in UAV-DarkBlur-Syn and UAV-DarkBlur-Real. Percentages are non-exclusive and use the full size of each subset.}
	\label{fig:scene_coverage}
	\vspace{-0.3cm}
\end{figure}
%%%

\section{Scene statistics}
\label{sec:annotation}

We use pretrained CLIP ViT-L/14~\cite{radford2021clip} to assign labels from a predefined set of scene categories. For UAV-DarkBlur-Syn, we annotate clear source frames before degradation synthesis. Each image may receive multiple scene labels. Variants sharing the same reference frame are assigned the most frequent complete label set within their group.

Let $\mathcal{L}_i$ denote the consolidated scene-label set for image $i$. For category $c$ and subset $D$, the image count and coverage are:
\begin{equation}
    n_D(c)=\sum\nolimits_{i\in D}\mathbf{1}[c\in\mathcal{L}_i],\quad p_D(c)=100\,\tfrac{n_D(c)}{N_D},
    \label{eq:scene_coverage}
\end{equation}
where $N_D$ is 20,901 for UAV-DarkBlur-Syn and 1,048 for UAV-DarkBlur-Real. Each synthetic pair counts as one sample, and each image contributes once per assigned category. Labels are non-exclusive, so coverage percentages may sum to more than 100\%. Vehicles and Pedestrians describe image content, with frequencies measured in images.
%%%
\begin{figure*}[!t]
	\centering
	\includegraphics[width=\textwidth]{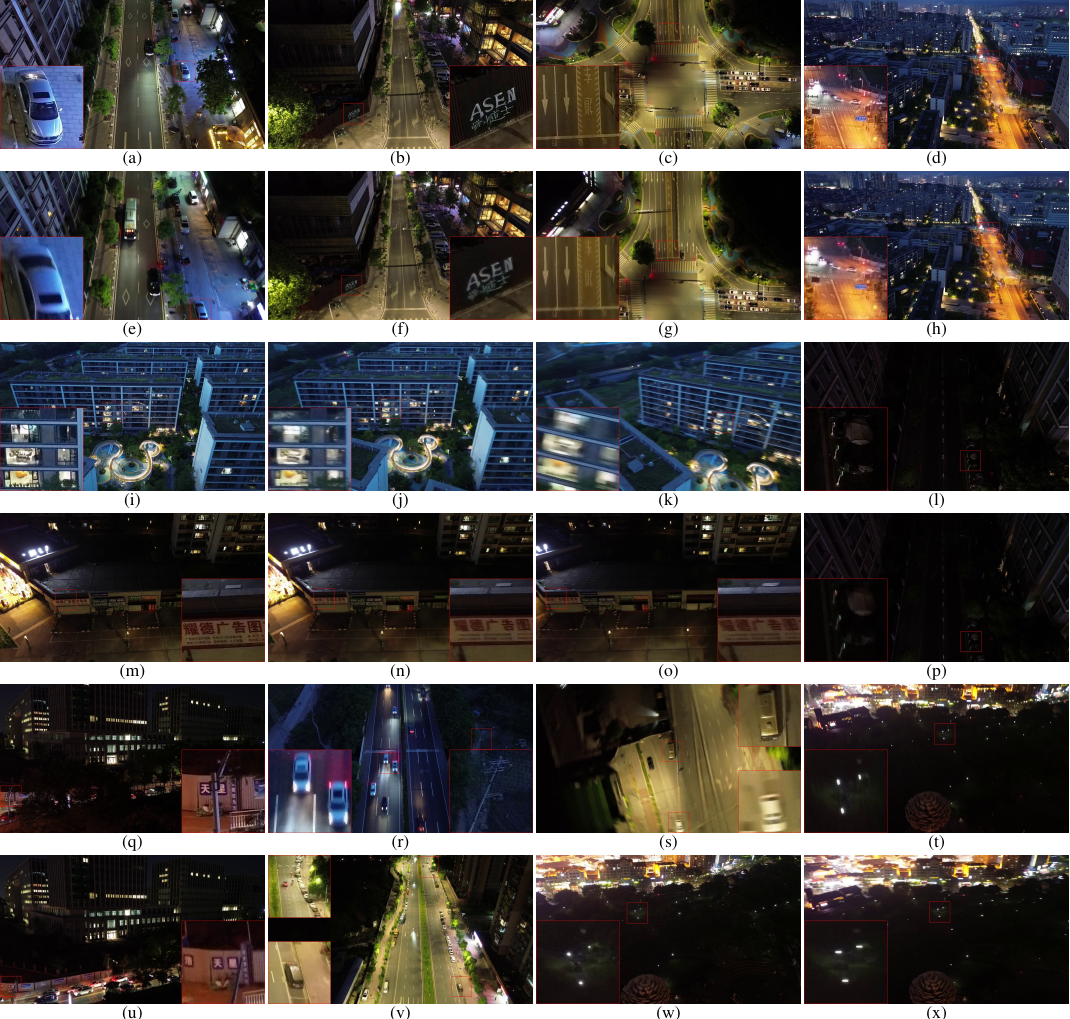}\par
	\vspace{-0.1cm}
	\caption{Characteristic blur patterns in UAV-DarkBlur-Real. (a, e) Low-altitude forward/backward translation. (b, f) Low-altitude lateral translation. (c, g) High-altitude forward/backward translation. (d, h) High-altitude lateral translation. (i--k) A stationary-platform reference and mild and pronounced yaw-related blur. (l, p) Motion blur under Pitch Black conditions. (m--o) A stationary-platform reference followed by horizontal acceleration. (q, u) A stationary-platform reference and vertical translation. (r) Moving vehicles with a nominally stationary UAV. (s) Rotational blur in a nadir view. (v) Stronger blur in nearby content in an oblique view. (w, t, x) A stationary-platform reference and light trails under forward/backward and lateral translation.}
	\label{fig:show_blur_kinds}
	\vspace{-0.3cm}
\end{figure*}
%%%

Every image retains at least one label.
% \Cref{tab:scene_counts} lists the consolidated categories.
 Aggregate annotation statistics are reported in \cref{tab:dataset_summary}.
The consolidated vocabulary contains 19 categories in UAV-DarkBlur-Syn and 18 in UAV-DarkBlur-Real, with 20 categories in their union. Buildings has the highest coverage in UAV-DarkBlur-Syn (44.51\%), followed by Road (22.05\%) and Park (17.93\%). UAV-DarkBlur-Syn also includes forests, grassland, farmland, and water-related scenes, providing varied natural and built content. UAV-DarkBlur-Real is more concentrated on Road (56.01\%), Vehicles (29.96\%), and Buildings (29.10\%). Pitch Black occurs in 20.42\% of UAV-DarkBlur-Real images. \Cref{fig:scene_coverage} compares within subset percentages to account for the different dataset sizes. The shared vocabulary facilitates comparison while preserving the distinct scene composition of the two subsets.

\section{Real-world blur}
\label{sec:real_blur_patterns}

\Cref{fig:show_blur_kinds} illustrates how blur appearance varies with the motion and viewing conditions recorded during acquisition. Enlarged regions highlight edge spreading and light trails.

\noindent\textbf{Camera and object motion.} The examples cover blur from UAV translation and rotation, as well as independent object motion. Translation spans low and high altitudes, horizontal acceleration, and vertical motion, while rotation includes yaw-related blur and a nadir view example.

In the oblique view example (v), nearby content exhibits stronger blur than distant content. This depth dependence supports using altitude and gimbal pitch as viewing geometry cues for spatially adaptive deblurring.

Subfigures (i--k) illustrate increasing yaw-related blur. The nadir view in (s) further shows how rotation produces spatially varying blur directions around the image center.
In \cref{fig:show_blur_kinds}(r), moving vehicles exhibit blur while the UAV is nominally stationary. Image features therefore complement the platform-motion cues recorded in flight logs.

\noindent\textbf{Light trails and low visibility.} Light trails in (t, x) reveal motion-induced spreading around bright sources, with (w) providing a stationary-platform reference. The Pitch Black examples (l, p) combine blur with low visibility, motivating joint low-light enhancement and deblurring.

\section{Method details}
\label{sec:method_details}

This appendix supplements the encoder components and decoder priors described in \cref{sec:method} with camera geometry, module formulations, and inverse-kernel construction details.

\subsection{Camera geometry}
\label{subsec:camera_geometry}

The DJI Mini 3 camera has a native sensor aspect ratio of $4/3$ and a nominal diagonal field of view of $82.1^{\circ}$, giving a width-to-diagonal ratio of $4/5$. For the $1920\times1080$ video mode, we assume that the full sensor width is retained while the vertical dimension is cropped to the video aspect ratio. Under the pinhole camera model~\cite{szeliski2022computer}, the horizontal and vertical fields of view are:
\begin{equation}
    \label{eq:camera_fov}
    \begin{aligned}
        \mathrm{FOV}_{h} &= 2\arctan\bigl(\tfrac{4}{5}\tan\bigl(\tfrac{82.1^{\circ}}{2}\bigr)\bigr) \approx 69.7^{\circ}, \\
        \mathrm{FOV}_{v} &= 2\arctan\bigl(\tfrac{9}{16}\tan\bigl(\tfrac{\mathrm{FOV}_{h}}{2}\bigr)\bigr) \approx 42.8^{\circ}.
    \end{aligned}
\end{equation}
These estimates determine the motion projection coefficients used to construct directional kernels and the normalized focal lengths used in the rotational maps. The vertical field of view also determines the angular offset of each image row for inverse depth estimation.

\subsection{SG and SCA}
\label{subsec:sg_sca}
The mixing feature extraction branch adopts Simple Gate (SG) and Simplified Channel Attention (SCA) from NAFNet~\cite{chen2022simple}. SG replaces conventional nonlinear activation with element-wise feature interaction, while SCA performs lightweight channel recalibration as follows:
\begin{equation}
    \label{eq:sg_sca}
    \begin{aligned}
        \bigl[X_1, X_2\bigr] &= \operatorname{Split}(X), \\
        \operatorname{SG}(X) &= X_1 \odot X_2, \\
        \operatorname{SCA}(X) &= X \odot
        \operatorname{Conv}_{1\times1}\bigl(\operatorname{GAP}(X)\bigr).
    \end{aligned}
\end{equation}
Here, $\operatorname{Split}$ partitions the input into two equal channel groups, $\odot$ denotes element-wise multiplication, and $\operatorname{GAP}$ denotes global average pooling.

\subsection{FDM and AFM}
\label{subsec:fdm_afm}
The Frequency Decomposition Module (FDM) and Adaptive Fusion Module (AFM) are adopted from FDIN~\cite{tian2026frequency}. FDM separates the input $X$ into a low-frequency base $X_l$ and a high-frequency residual $X_h$ using a content-adaptive smoothing filter:
\begin{equation}
    \label{eq:fdm}
    \begin{aligned}
        W_D &= \operatorname{Softmax}\bigl(\Phi_{\mathrm{FDM}}(X)\bigr), \\
        X_l &= \operatorname{DConv}\bigl(\operatorname{Pad}(X);W_D\bigr), \\
        X_h &= X-X_l,
    \end{aligned}
\end{equation}
where $\Phi_{\mathrm{FDM}}$ applies global average pooling, a $1\times1$ projection, and batch normalization. Softmax normalizes the kernel weights, and replication padding precedes the dynamic depth-wise convolution.

After the two frequency bands have been processed, AFM predicts content-dependent fusion weights. For enhanced features $\hat{X}_l$ and $\hat{X}_h$, AFM computes:
\begin{equation}
    \label{eq:afm}
    \begin{aligned}
        z &= \operatorname{Conv}_{1\times1}\bigl(\operatorname{GAP}(\hat{X}_l+\hat{X}_h)\bigr), \\
        u &= \operatorname{Concat}\bigl(\operatorname{Conv}_{l}(z), \operatorname{Conv}_{h}(z)\bigr), \\
        [A_l,A_h] &= \operatorname{Split}\bigl(\operatorname{Softmax}(u)\bigr), \\
        X_f &= \operatorname{Conv}_{1\times1}\bigl(A_l\odot \hat{X}_l + A_h\odot \hat{X}_h\bigr).
    \end{aligned}
\end{equation}
Here, $X_f=\operatorname{AFM}(\hat{X}_l,\hat{X}_h)$ is the fused feature, and softmax normalizes the two band weights for each channel.

\subsection{Simple blur kernel generator}
\label{subsec:simple_kernel_details}

The Simple Blur Kernel Generator (SBKG) uses the camera geometry in \cref{subsec:camera_geometry} to map flight motion to image displacement. For image width $W$ and height $H$, the rotational projection coefficients $K_{yaw}$ and $K_{pitch}$ are expressed in pixels per degree, while the translational coefficients $K_{trans}^{x}$ and $K_{trans}^{y}$ are focal lengths in pixels~\cite{szeliski2022computer}:
\begin{equation}
    \label{eq:calibration_coeffs}
    \begin{aligned}
        K_{yaw} &= \tfrac{W}{\mathrm{FOV}_{h}}, & K_{pitch} &= \tfrac{H}{\mathrm{FOV}_{v}}, \\
        K_{trans}^{x} &= \tfrac{W/2}{\tan(\mathrm{FOV}_{h}/2)}, & K_{trans}^{y} &= \tfrac{H/2}{\tan(\mathrm{FOV}_{v}/2)}.
    \end{aligned}
\end{equation}
The rotational coefficients use fields of view in degrees and angular speeds in degrees per second.

For $N_f$ consecutive source frames captured at frame rate $\mathrm{FPS}$, the effective exposure duration is $\Delta t=(N_f-1)/\mathrm{FPS}$. We express the relative image-plane trajectory over $t\in[-0.5,0.5]$ as $p_x(t)=c_x^1t+c_x^2t^2$ and $p_y(t)=c_y^1t+c_y^2t^2$. The first-order coefficients encode translational motion and pitch rotation:
\begin{equation}
    \label{eq:first_order_coeffs}
    \begin{aligned}
        c_x^1 &= \bigl(K_{trans}^{x}\tfrac{v_h}{h}\bigr)\Delta t, \\
        c_y^1 &= \bigl(K_{trans}^{y}\tfrac{v_v}{h}+K_{pitch}\omega_{pitch}\bigr)\Delta t,
    \end{aligned}
\end{equation}
where $v_h$ is horizontal speed, $v_v$ is signed vertical speed, $h$ is altitude, and $\omega_{pitch}$ is gimbal pitch angular speed. The second-order coefficients parameterize curvature using gimbal yaw and pitch angular speeds:
\begin{equation}
    \label{eq:second_order_coeffs}
    \begin{aligned}
        c_x^2 &= \tfrac{1}{2}K_{yaw}\omega_{yaw}\Delta t, \\
        c_y^2 &= \tfrac{1}{2}K_{pitch}\omega_{pitch}\Delta t.
    \end{aligned}
\end{equation}
Substituting these coefficients gives the trajectory in \cref{eq:simple_kernel_trajectory}. The signed vertical and angular speeds retain directional information, while the quadratic terms provide a compact parameterization of curved candidates.

We uniformly sample $N_f$ points over $t\in[-0.5,0.5]$ and place the trajectory origin at the center of a discrete $S\times S$ kernel grid. Gaussian accumulation~\cite{lindeberg2013scale} distributes each sampled point over neighboring pixels with smoothing width $\sigma=0.8$ and support $S=31$. Using integer coordinates $(i,j)$ relative to the kernel center, we compute:
\begin{equation}
    \label{eq:kernel_rasterization}
    \begin{aligned}
        \widetilde{K}(i,j) &= \sum\nolimits_{k=1}^{N_f}\exp\bigl(-\tfrac{(i-p_x(t_k))^2+(j-p_y(t_k))^2}{2\sigma^2}\bigr), \\
        K(i,j) &= \tfrac{\widetilde{K}(i,j)}{\sum\nolimits_{i',j'}\widetilde{K}(i',j')}.
    \end{aligned}
\end{equation}
We select $N=9$ prototypes from the normalized candidates to form the fixed set $\mathcal{K}=\{K_n\}_{n=1}^{N}$, with $K_n\in\mathbb{R}^{31\times31}$. GMG provides the complementary spatial guidance from each image's flight states.

\subsection{Geometry map generator}
\label{subsec:geometry_map_details}

The Geometry Map Generator (GMG) combines viewing geometry with motion magnitudes to form spatial priors. We first describe the ground-plane approximation for translation, then relate the rotational maps to the motion field.

\begin{figure}[t]
    \centering
    \includegraphics[width=\linewidth]{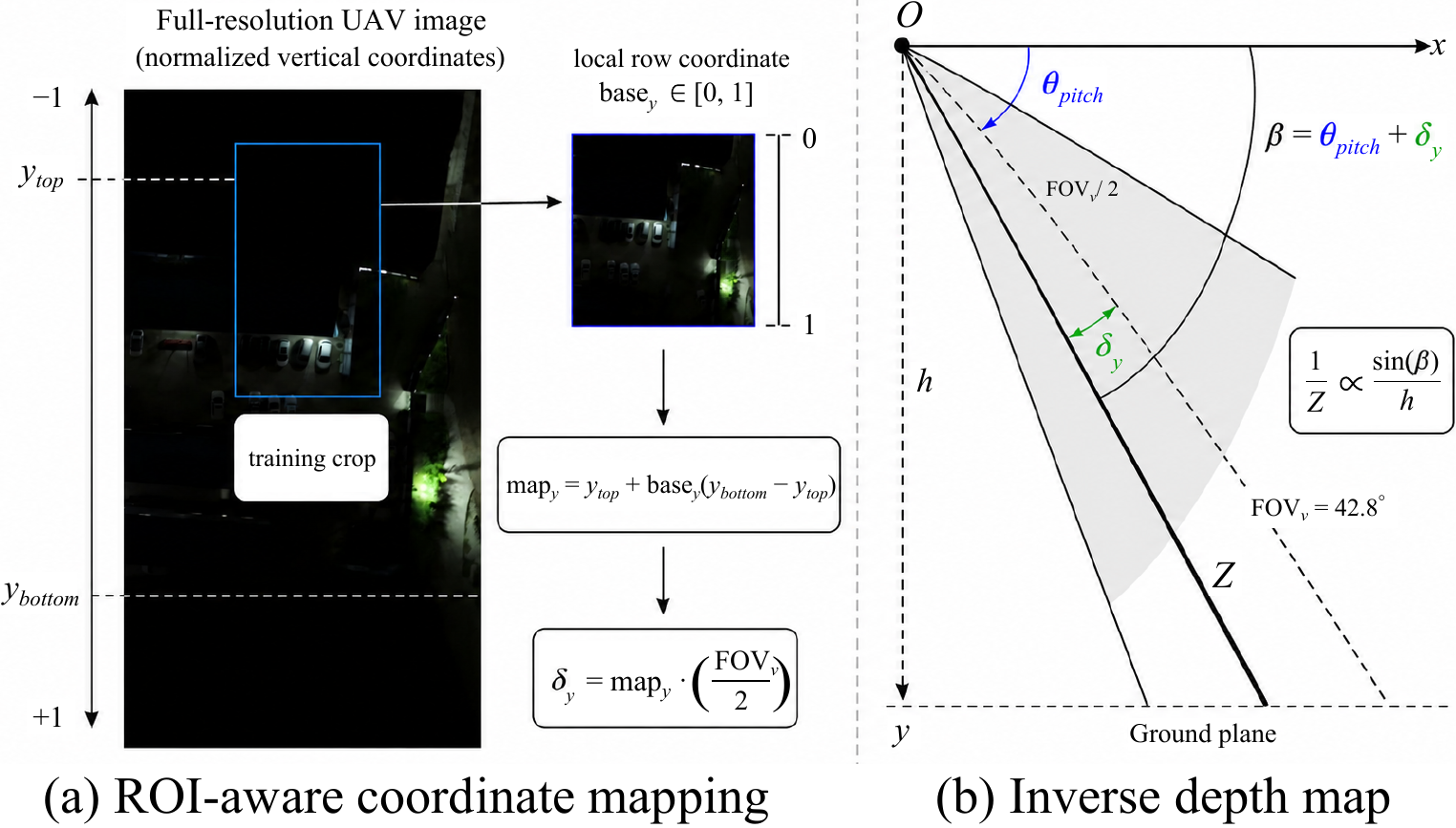}
    \vspace{-0.4cm}
    \caption{Ground-plane geometry used to construct the approximate inverse-depth prior from altitude and gimbal pitch.}
    \label{fig:inverse_depth_map}
    \vspace{-0.3cm}
\end{figure}

\begin{figure*}[!t]
	\centering
	\includegraphics[width=\textwidth]{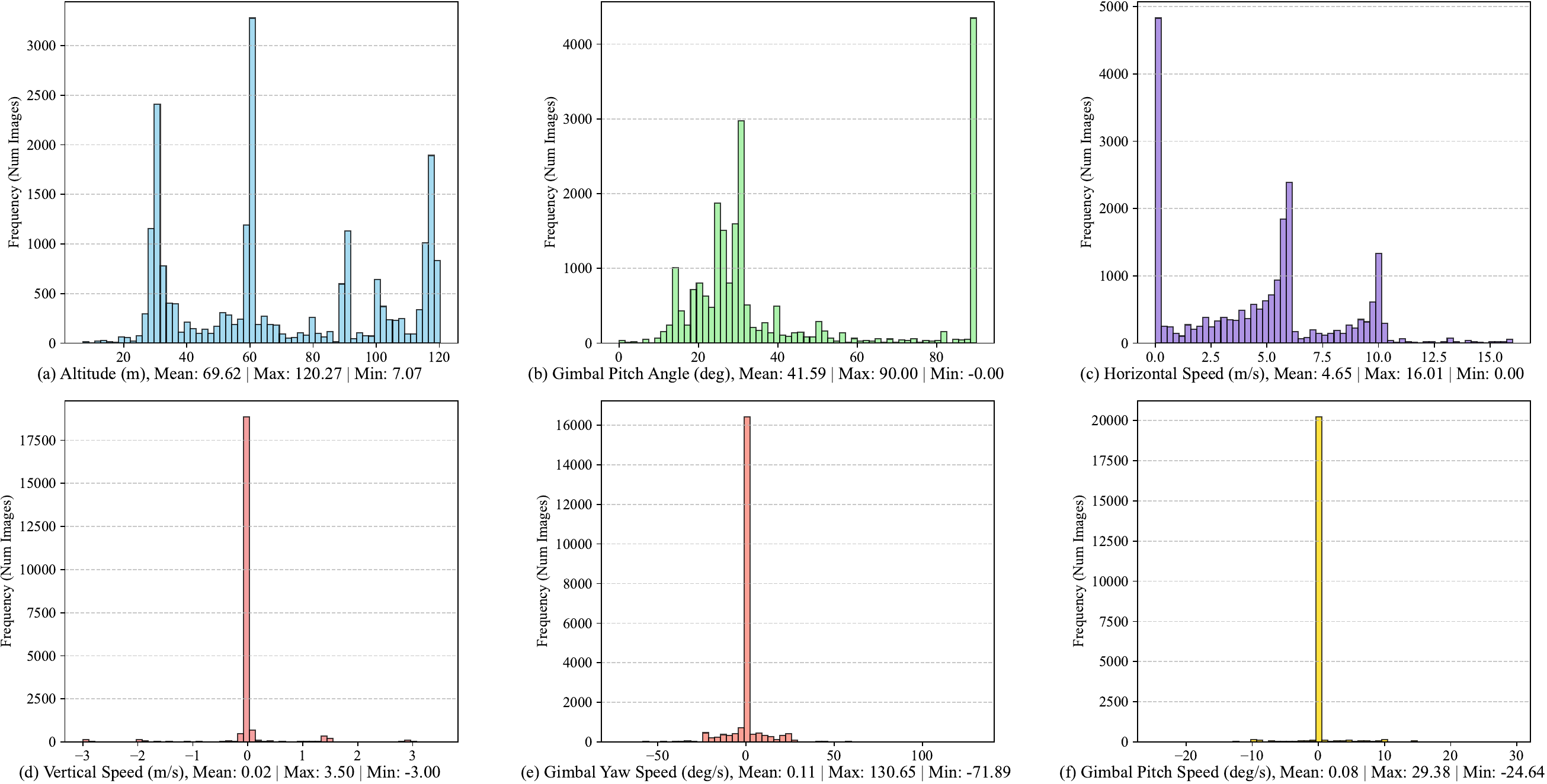}
	\caption{Flight-state distributions over UAV-DarkBlur-Syn and UAV-DarkBlur-Real combined. Panels show relative altitude, downward gimbal pitch angle, horizontal speed, vertical speed, and gimbal yaw and pitch angular speeds. A pitch angle of $0^\circ$ denotes a horizontal view and $90^\circ$ a nadir view. Frequencies count image samples.}
	\label{fig:flight_states}
	\vspace{-0.2cm}
\end{figure*}

\noindent\textbf{Viewing geometry and translation.}
Let $x,y\in[-1,1]$ denote image coordinates centered at the principal point, with $y$ increasing toward the bottom of the image. We define the normalized focal lengths and linearly map the row coordinate to the vertical angle offset as follows:
\begin{equation}
    \label{eq:map_camera_coordinates}
    \begin{aligned}
        f_x &= \tfrac{1}{\tan(\mathrm{FOV}_h/2)},\quad
        f_y = \tfrac{1}{\tan(\mathrm{FOV}_v/2)}, \\
        \delta_y &= y\,\tfrac{\mathrm{FOV}_v}{2}.
    \end{aligned}
\end{equation}
The gimbal pitch $\theta_{pitch}$ is measured downward from the horizontal. As illustrated in \cref{fig:inverse_depth_map}, a viewing ray in the vertical plane has depression angle $\theta_{pitch}+\delta_y$. For rays intersecting the ground plane, the ray distance $Z$ satisfies:
\begin{equation}
    \label{eq:ground_plane_distance}
    Z\sin(\theta_{pitch}+\delta_y)=h,
\end{equation}
which gives the row-wise approximation $M_{depth}(y)\approx Z^{-1}$, reflecting stronger translational blur in nearer regions. Given the small inverse depths at the altitudes and pitch angles in \cref{fig:flight_states}, we scale up this prior before weighting it by speed. As the combined yaw and pitch rate increases, we attenuate the depth prior to give greater relative weight to position-dependent rotation.

%%%
%%%

Translational image motion scales with speed and inverse depth~\cite{torralba2024foundations}. Weighting $M_{depth}$ by $|v_h|$ and $|v_v|$ gives $M_{trans}^{h}$ and $M_{trans}^{v}$, respectively. These maps encode relative blur strength for the two platform translation components and emphasize nearby content during translation.

%%%
%%%

\noindent\textbf{Rotational motion field.}
We express the rotational component of the perspective motion field~\cite{torralba2024foundations} in unit-focal-length coordinates $\xi=x/f_x$ and $\eta=y/f_y$ as follows:
\begin{equation}
    \label{eq:rotation_field_normalized}
    \begin{aligned}
        \xi_r &= a\xi\eta-b(1+\xi^2)+c\eta, \\
        \eta_r &= a(1+\eta^2)-b\xi\eta-c\xi.
    \end{aligned}
\end{equation}
Here, $(a,b,c)$ are angular-velocity components about the horizontal, vertical, and optical camera axes, respectively. Angular rates in this differential model are expressed in radians per unit time. The absence of scene depth explains why rotational motion supplies positional cues complementary to the inverse-depth-weighted translation maps.

In image coordinates, we retain the horizontal component of image velocity for yaw about the vertical camera axis ($a=c=0$) and the vertical component for pitch about the horizontal camera axis ($b=c=0$):
\begin{equation}
    \label{eq:rotation_axis_responses}
    \begin{aligned}
        x_{yaw} &= -b f_x\bigl(1+\tfrac{x^2}{f_x^2}\bigr), \\
        y_{pitch} &= a f_y\bigl(1+\tfrac{y^2}{f_y^2}\bigr).
    \end{aligned}
\end{equation}
GMG uses the magnitudes of these components as spatial priors, weighting the yaw and pitch templates by the recorded angular speed magnitudes $|\omega_{yaw}|$ and $|\omega_{pitch}|$ to obtain $M_{yaw}$ and $M_{pitch}$, respectively.

The yaw map varies only with $x$, while the pitch and translation maps vary only with $y$. Concatenating these four geometry maps yields $M_{\mathrm{prior}}\in\mathbb{R}^{4\times H\times W}$. As described in \cref{subsec:decoder}, a shared predictor converts this prior into the scalar blur map $M$, from which each GKM predicts mixing coefficients $A_n$ for the feature maps filtered by the fixed inverse kernels.

\subsection{Inverse-kernel construction}
\label{subsec:inverse_kernel_details}

To reduce filtering cost, we apply padding/cropping to each $31\times31$ prototype $K_n$ before Wiener inversion, obtaining $K_n^{(15)}\in\mathbb{R}^{15\times15}$. Wiener inversion~\cite{wiener1949extrapolation} is then performed in the frequency domain:
\begin{equation}
    \label{eq:wiener_kernel}
    K_n^{\dagger} = \mathcal{F}^{-1}\Bigl(\tfrac{\overline{\mathcal{F}(K_n^{(15)})}}{|\mathcal{F}(K_n^{(15)})|^2+\lambda_{\mathrm{W}}}\Bigr),
\end{equation}
where $\lambda_{\mathrm{W}}=10^{-3}$ is the fixed Wiener regularizer used to limit noise amplification.

Truncated singular value decomposition (SVD) retains the leading $R$ rank-one components:
\begin{equation}
    \label{eq:kernel_svd}
    \hat{K}_n^{\dagger} = \sum\nolimits_{r=1}^{R} s_{n,r}\,u_{n,r}v_{n,r}^{\top}.
\end{equation}
Here, $s_{n,r}$ is the $r$-th singular value, and $u_{n,r}$ and $v_{n,r}$ are its left and right singular vectors. We use $R=7$ and a common $15\times15$ support for $\hat{K}_n^{\dagger}$ at all decoder stages. The inverse kernels are shared across feature channels and applied in parallel through depth-wise convolution. Truncation preserves dominant structures while attenuating weak oscillatory components~\cite{xu2014deep}, as illustrated in \cref{fig:all_pseudo_inverse_rank_7_comparison}.

%%%
\begin{figure}[!t]
	\centering
		\includegraphics[width=\linewidth]{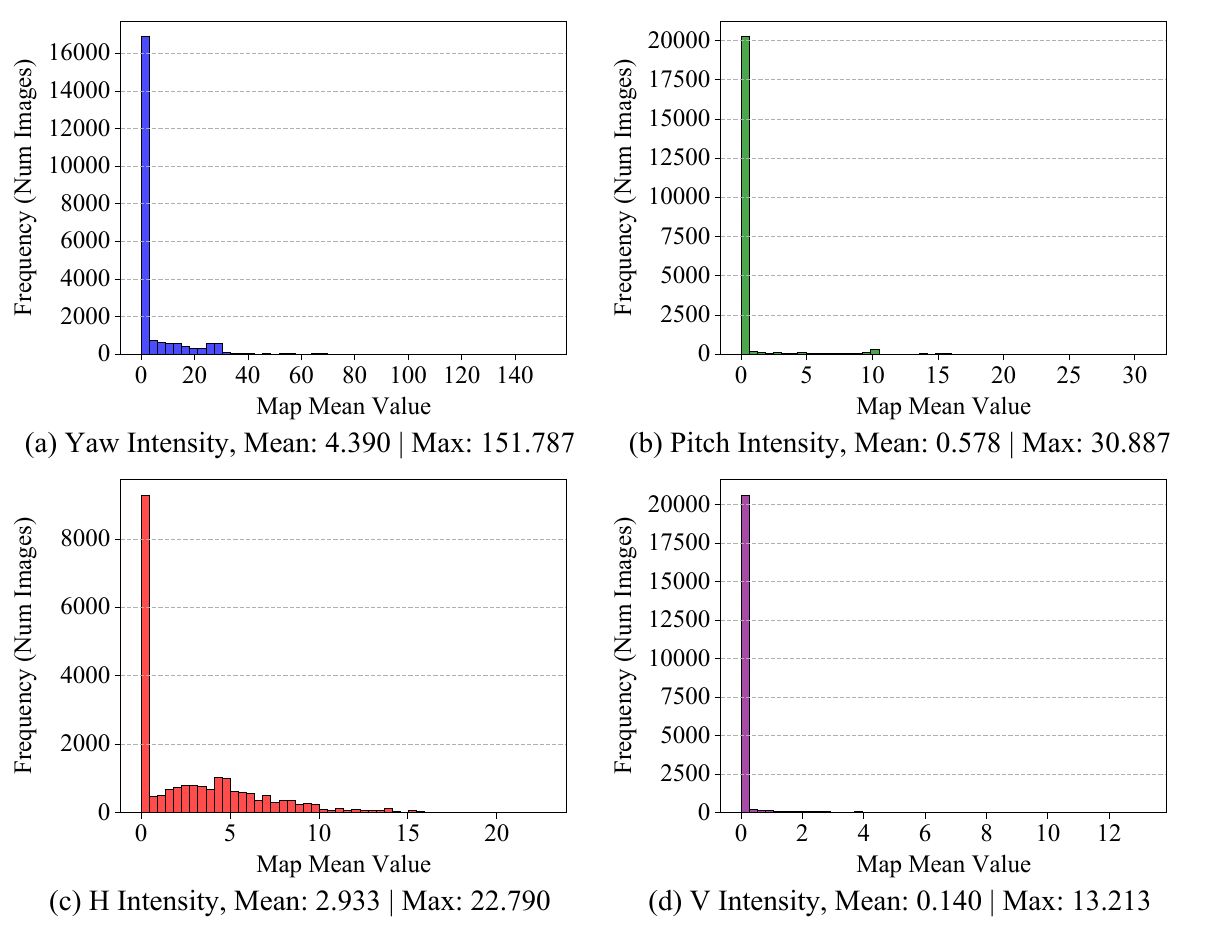}
	\caption{Distributions of mean map values across UAV-DarkBlur-Syn and UAV-DarkBlur-Real. Each sample contributes one spatial mean per map. H and V denote horizontal and vertical translation, respectively.}
	\label{fig:prior_intensities}
	\vspace{-0.2cm}
\end{figure}
%%%

\section{Flight-state priors}
\label{sec:flight_priors}

\Cref{fig:flight_states,fig:prior_intensities} summarize the flight-state parameters and corresponding geometric priors for all 21,949 samples in UAV-DarkBlur. Each synthetic variant contributes one observation. The following analysis relates these sample distributions to the spatial patterns of the priors.

\subsection{Flight conditions}

\Cref{fig:flight_states} shows a range of state parameters, with relative altitudes from 7.07 to 120.27\,m and downward pitch angles from $0^\circ$ to $90^\circ$. Samples involve several altitudes and viewing angles, indicating non-uniform coverage. Horizontal speeds span a broad range, whereas vertical and angular speeds cluster near zero, consistent with typical UAV operation. The observed range of each parameter defines its sampling interval in the randomized flight-state ablation (D1) in \cref{subsec:ablation}. UAV-DarkBlur therefore covers different motion conditions as well as oblique and nadir views. This variation motivates conditioning restoration on altitude and camera pitch alongside speed, since the same platform speed can produce different projected motion under different viewing geometries.

\subsection{Prior distributions}

\Cref{fig:prior_intensities} shows mean map values of $M_{yaw}$, $M_{pitch}$, $M_{trans}^{h}$, and $M_{trans}^{v}$. Yaw, pitch, and vertical translation values cluster near zero with long positive tails, while horizontal translation spans a broader range of nonzero values. These distinct distributions support retaining complementary motion components.
%Each histogram uses the scale of its corresponding prior channel.

\subsection{Spatial variation}

\begin{figure}[t]
    \centering
    \includegraphics[width=\linewidth]{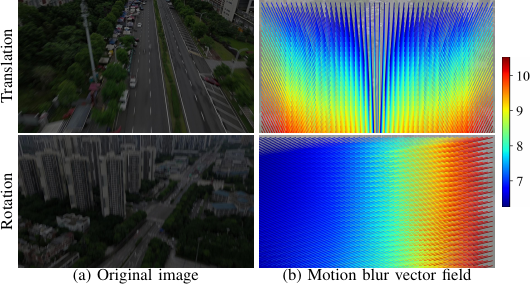}
    \caption{UAV images and their illustrative translation and rotation fields. The color bar shows relative motion magnitude on a visualization scale distinct from the units of the geometry maps.}
    \label{fig:directional_variation}
    \vspace{-0.2cm}
\end{figure}

\Cref{fig:directional_variation} illustrates the depth-dependent translation and position-dependent rotation discussed in \cref{subsec:decoder}. The translation field changes direction across the image width and strengthens toward the nearby foreground, consistent with the depth weighting in $M_{trans}^{h}$. In the rotation example, yaw produces pronounced blur across the frame along the projected direction of rotation, with strength varying by image position.

%%%
%%%

\bibliographystyle{IEEEtranN}
\bibliography{ref}

\end{document}